%% file: main.tex
\documentclass[10pt,twocolumn,letterpaper]{article}

\usepackage[pagenumbers]{cvpr}

\input{preamble}

\definecolor{cvprblue}{rgb}{0.21,0.49,0.74}
\usepackage[pagebackref,breaklinks,colorlinks,allcolors=cvprblue]{hyperref}

\title{\ourtitle}

\author{
 Hou In Ivan Tam \quad Manolis Savva \\
 Simon Fraser University \\
  {\small{\url{https://3dlg-hcvc.github.io/EgoRecall/}}}
}

\begin{document}

\input{fig/teaser}
\twocolumn[{
    \maketitle
    \figfirstpagefigure
}]

\input{sec/0-abstract}

\input{sec/1-introduction}

\input{sec/2-related}

\input{sec/3-dataset}

\input{sec/4-benchmark}

\input{sec/5-result}

\input{sec/5z-application}
\input{sec/6-conclusion}

\input{sec/6z-acknowledgement}

{
    \small
    \bibliographystyle{ieeenat_fullname}
    \bibliography{main}
}

\input{sec/X-supplement}

\end{document}

%% file: preamble.tex
\usepackage[utf8]{inputenc}
\usepackage[T1]{fontenc}
\usepackage{nicefrac}
\usepackage{microtype}

\usepackage{makecell}
\usepackage{tabularx}
\usepackage{multirow}
\usepackage{colortbl}

\usepackage{dblfloatfix}

\usepackage{xparse}

\usepackage[frozencache,cachedir=minted-cache]{minted}
\newcommand{\ourtitle}{EgoRecall: 3D Visual Grounding from Streaming Egocentric Observations}
\newcommand{\ours}{EgoRecall\xspace}
\newcommand{\task}{\ours}

\newcommand{\mypara}[1]{\vspace{2pt}\noindent\textbf{#1}}

\newcommand{\cov}{\ensuremath{\mathrm{Cov}\%}\xspace}
\newcommand{\fsys}{\ensuremath{\mathrm{F1}_{\mathrm{full}}}\xspace}
\newcommand{\fsysbf}{\textbf{F1\textsubscript{full}}\xspace}
\newcommand{\fcom}{\ensuremath{\mathrm{F1}_{\mathrm{sel}}}\xspace}
\newcommand{\fcombf}{\textbf{F1\textsubscript{sel}}\xspace}
\newcommand{\topone}{\ensuremath{\mathrm{Top}\text{-}1}\xspace}

%% file: fig/teaser.tex
\newcommand{\figfirstpagefigure}{
\vspace{-3em}
\begin{center}

\captionsetup{type=figure}
\includegraphics[width=1\textwidth, trim=0 0 0 0.8cm, clip]{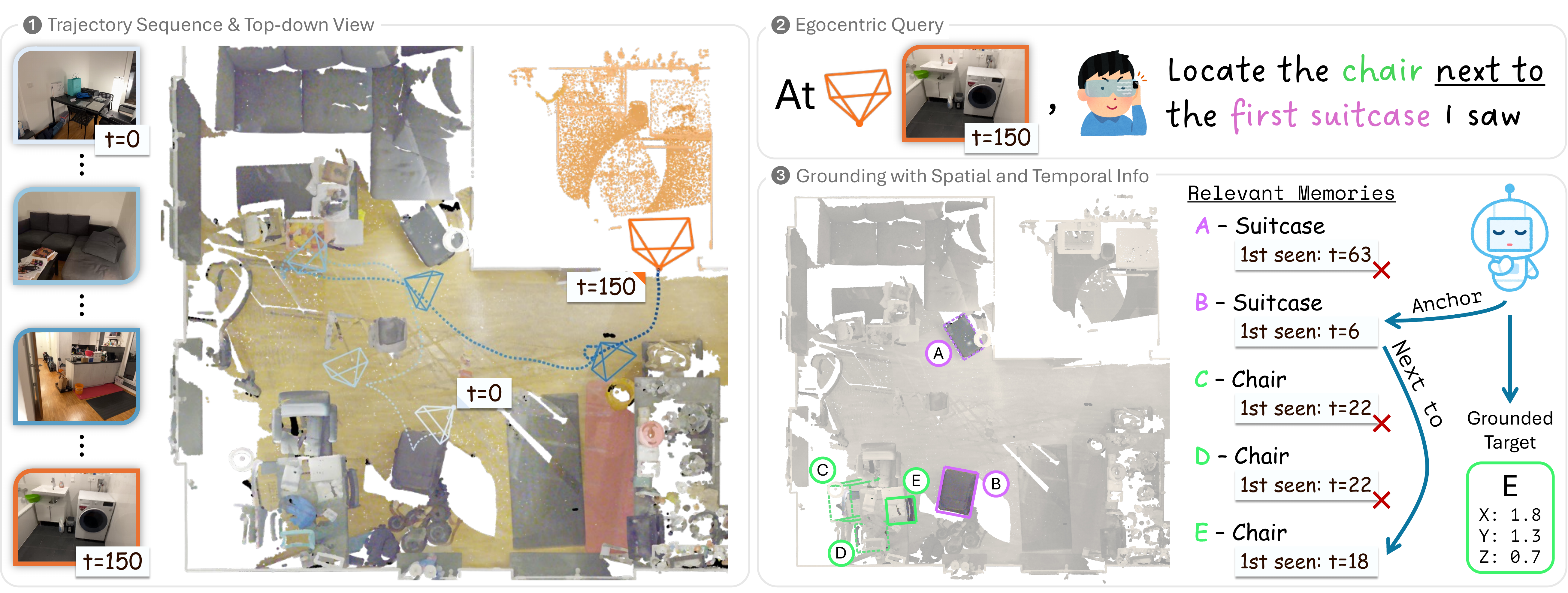}
\vspace{-2em}
\captionof{figure}{
    \textbf{Streaming egocentric 3D visual grounding (\task).}
    Unlike conventional 3DVG, which assumes a complete scene is available in advance, our task grounds language using only the partial experience accumulated by an agent over time.
    \textbf{Left}: an agent perceives the scene through a stream of egocentric views and builds a representation of the environment over time.
    \textbf{Right}: at query time $\tau$, it receives a referring expression that may depend on \emph{when} objects were observed (e.g., their order or recency) and \emph{how} they were observed (e.g., relative position from a previous viewpoint).
    The agent must identify the referenced objects in 3D, even when no longer visible.
}
\label{fig:teaser}

\end{center}
}

%% file: sec/0-abstract.tex
\begin{abstract}
We introduce streaming egocentric 3D visual grounding, where an agent resolves referring expressions using only the partial observation history available at query time.
Unlike conventional 3DVG, which assumes a complete scene representation, queries may depend on when and how objects were encountered as well as their spatial relationships.
We present \ours, the first benchmark for this task, comprising 2.25M timestamped queries generated by a compositional DSL over observation history, egocentric relationships, and allocentric structure.
Queries are defined with respect to the observations available at their timestamps and may refer to either currently visible or previously observed objects, requiring persistent scene memory.
We evaluate VLM-, 3D-, and memory-based methods under protocols that separate perception from grounding.
The task is challenging, with our strongest system achieving only 14.1 F1.
Our experiments show that modeling observation history and camera-relative relationships improves performance, but targets no longer visible remain particularly challenging.
We will release our code and dataset.
\end{abstract}
\vspace*{-12pt}

%% file: sec/1-introduction.tex
\section{Introduction}
\label{sec:intro}

3D visual grounding (3DVG) connects language to physical space.
Given a referring expression such as ``the chair closest to the TV,'' a system must localize the entity or entities it denotes in a 3D environment, typically by predicting 3D bounding boxes or selecting the corresponding objects from a set of candidate instances~\cite{achlioptas2020referit3d,chen2020scanrefer}.
This task is central to robotics, embodied AI, and augmented reality (AR), where agents must ground natural-language instructions in the physical world for navigation, object manipulation, and scene understanding.
However, almost all existing work studies 3DVG in an \emph{offline} setting, where a complete scene representation (e.g., scanned point cloud, reconstructed mesh, or complete video) is available before a query is issued.

Consider a user wearing smart glasses in an unfamiliar office building.
After walking through several rooms, they ask their smart assistant to guide them back to ``the cabinet to the right of the first sink I encountered.''
Resolving this request requires identifying the first sink from the user's observation history, recovering the viewpoint from which it was encountered, and localizing the cabinet to its right, even though both objects may have long since left the field of view.
Unlike offline 3DVG, the system must therefore ground language from a stream of partial egocentric observations.

This setting introduces three complementary axes of reference (\cref{fig:axes}): \emph{observation history}, including order and recency; \emph{egocentric relationships}, defined relative to the observer's viewpoint; and \emph{allocentric structure} among objects.
Together, they support references based not only on what objects look like or where they are, but also on when and how they were encountered.
Such expressions cannot be handled by standard offline 3DVG because they require an observer with a history.

\input{fig/axes}

Traditional work on referring expressions in videos~\cite{gavrilyuk2018actor,khoreva2018video} focuses on segmenting objects in frames and does not include time-dependent queries or localizing referents in 3D.
Recent work has benchmarked video question answering (VideoQA) for time-dependent questions~\cite{wang2026keep,forte2026egostream} but the task is to answer a question about an object from multiple-choice options.
Our task instead models the 3D space based on observed objects, and grounds a referring expression to the correct referent(s) from all objects observed thus far.

To the best of our knowledge, no existing dataset provides the supervision required for our task: an observation history, a precise query timestamp, and ground-truth referents defined by the observations available at that time.
To address this gap, we present \emph{\ours}, a dataset and benchmark for 3D visual grounding from streaming egocentric observations.
Built from ScanNet++~\cite{yeshwanth2023scannet++} scenes, \ours contains 2.25M queries over 183 indoor environments.
For each scene, we rasterize the annotated 3D geometry along its capture trajectory to obtain per-frame object visibility records, then apply a domain-specific language (DSL) that composes temporal, egocentric, and allocentric operators to generate timestamped grounding queries.
The resulting programs are verbalized as natural-language expressions.
Because each query is generated from an executable program, we can derive its ground-truth referents at every timestamp and support controlled balancing and fine-grained evaluation by operator family, reference axis, and target visibility.

We adapt and evaluate five methods spanning video-, 3D-, and memory-based approaches on \ours.
Our results show that existing approaches remain far from solving the task.
Explicit modeling of observation history and camera-relative geometry substantially improves grounding, yet targets that must be recovered from earlier observations remain harder than those currently visible.
In summary, we: 1) introduce \emph{streaming egocentric 3D visual grounding}, where queries are resolved from partial observation histories; 2) present \emph{\ours}, the first benchmark for this task generated using a compositional DSL; and 3) \emph{systematically evaluate VLM-, 3D-, and memory-based methods}, providing insights and showing there is much space for future work.

%% file: fig/axes.tex
\begin{figure}[t]
  \centering
  \includegraphics[width=\linewidth]{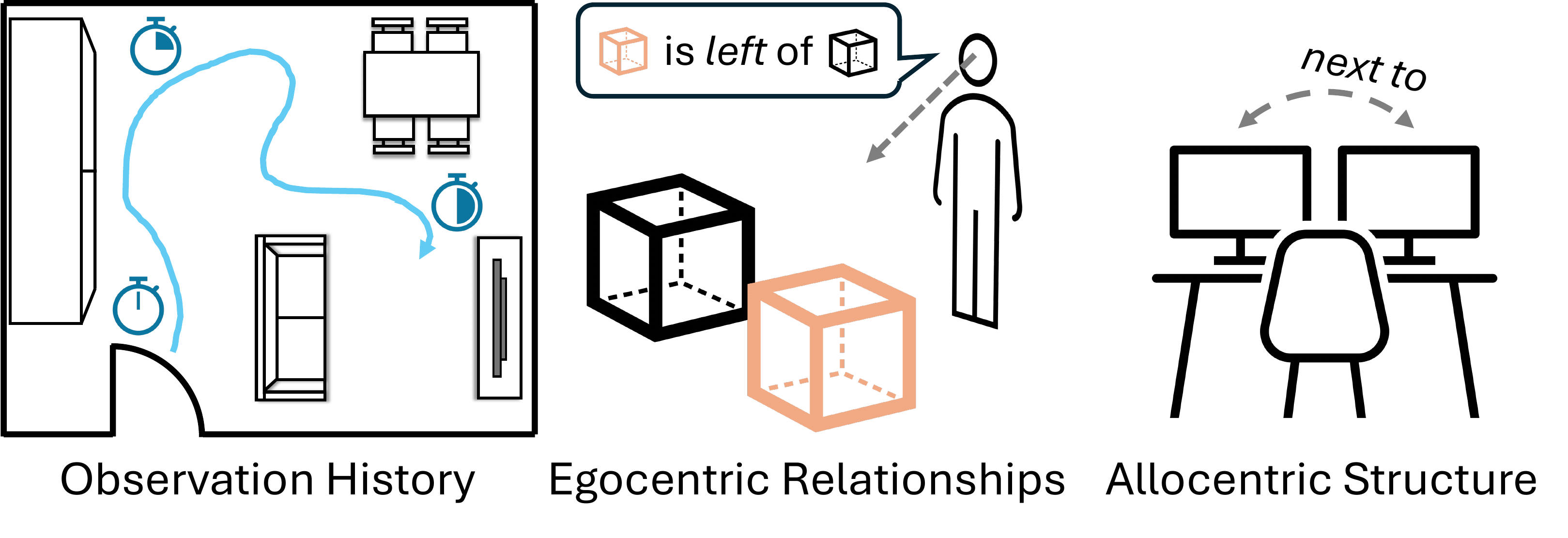}
  \vspace{-2em}
  \caption{
    \textbf{Reference axes.}
    \emph{Observation history} identifies objects by when and how they were encountered.
    \emph{Egocentric relationships} describe spatial relations relative to the observer's viewpoint.
    \emph{Allocentric structure} captures viewpoint-independent object relations.
    Together, these axes support compositional references requiring joint reasoning over geometry and observation history.
  }
  \vspace{-1.5em}
  \label{fig:axes}
\end{figure}

%% file: sec/2-related.tex
\section{Related Work}
\label{sec:related}

\input{fig/dataset}

\mypara{Offline 3D Visual Grounding.}
Prior work on 3DVG typically assumes that a complete 3D scene is available beforehand (i.e., offline grounding)~\cite{chen2020scanrefer,achlioptas2020referit3d,huang2021text,feng2021free,yuan2021instancerefer,zhao20213dvg,chen2022language,hsu2023ns3d,yang2021sat,huang2022multi,bakr2022look,jeon2026masking}.
ScanRefer~\cite{chen2020scanrefer} and ReferIt3D~\cite{achlioptas2020referit3d} established widely used benchmarks for grounding language in reconstructed indoor scenes.
Multi3DRefer~\cite{zhang2023multi3drefer} relaxes the single-target assumption by allowing a query to refer to zero, one, or multiple objects.
More recent work broadens 3DVG toward pretrained and open-vocabulary 3D-language models.
3D-VisTA~\cite{zhu20233d} learns transferable 3D-language representations, while 3D-LLM~\cite{hong20233d} and Chat-Scene~\cite{huang2024chat} connect structured 3D scene representations with large language models.
LLM-Grounder~\cite{yang2024llm} uses an LLM to reason over candidate objects for zero-shot open-vocabulary grounding, PQ3D~\cite{zhu2024unifying} unifies grounding with a broader set of 3D vision-language tasks through promptable queries, and SeeGround~\cite{li2025seeground} uses query-aligned views of a reconstructed scene for zero-shot grounding.
GroundFlow~\cite{lin2025groundflow} introduces dependencies across a sequence of grounding instructions, but still assumes the underlying 3D scene is fully available.

Queries considered by these works can contain viewpoint-dependent expressions, such as selecting an object to the left while facing an anchor~\cite{achlioptas2020referit3d,zhang2023multi3drefer,yuan2021instancerefer,zhao20213dvg,yang2021sat,huang2022multi,bakr2022look,zhu20233d}.
However, in these cases the viewpoint is explicitly specified as part of the query over a complete scene.
We instead consider a more practical and challenging setting in which a query may depend on the observer's past viewpoints and observations, including time-dependent expressions, requiring a model to reason over a history of egocentric observations.

\mypara{Egocentric Spatial Understanding.}
A complementary line of work studies spatial understanding from sequential egocentric observations rather than complete 3D scenes.
Early work considers episodic object localization~\cite{grauman2022ego4d,mai2023egoloc} and question answering (QA)~\cite{di2024grounded}, while recent methods address spatial reasoning in VLMs~\cite{zhu2025struct2d,huang20253drs,zhang2025flatland,wu2025spatial,zheng2025learning,jiang2026proxy3d,chen2026egomind,fan2026vlm}, with QA as a common evaluation task.
Thinking in Space~\cite{yang2025thinking} evaluates recovery of scene-level spatial structure from video, while GPT4Scene~\cite{qi2026gpt4scene}, GS-Reasoner~\cite{chen2026reasoning}, and DEGround~\cite{zhang2026deground} study representations for end-to-end grounding that model spatial, but not temporal, relationships.
Embodied methods instead build spatial representations incrementally during navigation~\cite{yokoyama2024vlfm,anwar2025remembr,xu2025embodiedsam,yang20253d,wang2026dynam3d} for tasks such as object search.
MTU3D~\cite{zhu2025move} combines online spatial memory with grounding and exploration from partial RGB-D observations.

Most closely related to our setting are two recent egocentric video question-answering (VideoQA) benchmarks that make observation history itself part of the problem.
UCS-Bench~\cite{wang2026keep} studies \emph{user-centric continual spatial reasoning}, where questions are issued at specific times in an egocentric stream and their answers can change as the user moves, requiring spatial memory aligned with the user's evolving pose.
EgoStream~\cite{forte2026egostream} similarly evaluates episodic memory under streaming observations and introduces an \emph{Answer Validity Window} to distinguish model forgetting from answers becoming invalid as the observed world evolves.
These works share our motivation that spatial reasoning should be grounded in an observer's evolving history, but formulate the problem as VideoQA.
We instead study 3D visual grounding: rather than answering a question about a specified entity, a model must resolve a referring expression among all objects observed so far and return the corresponding 3D object instance(s).

%% file: fig/dataset.tex
\begin{figure*}
  \centering
  \includegraphics[width=\linewidth]{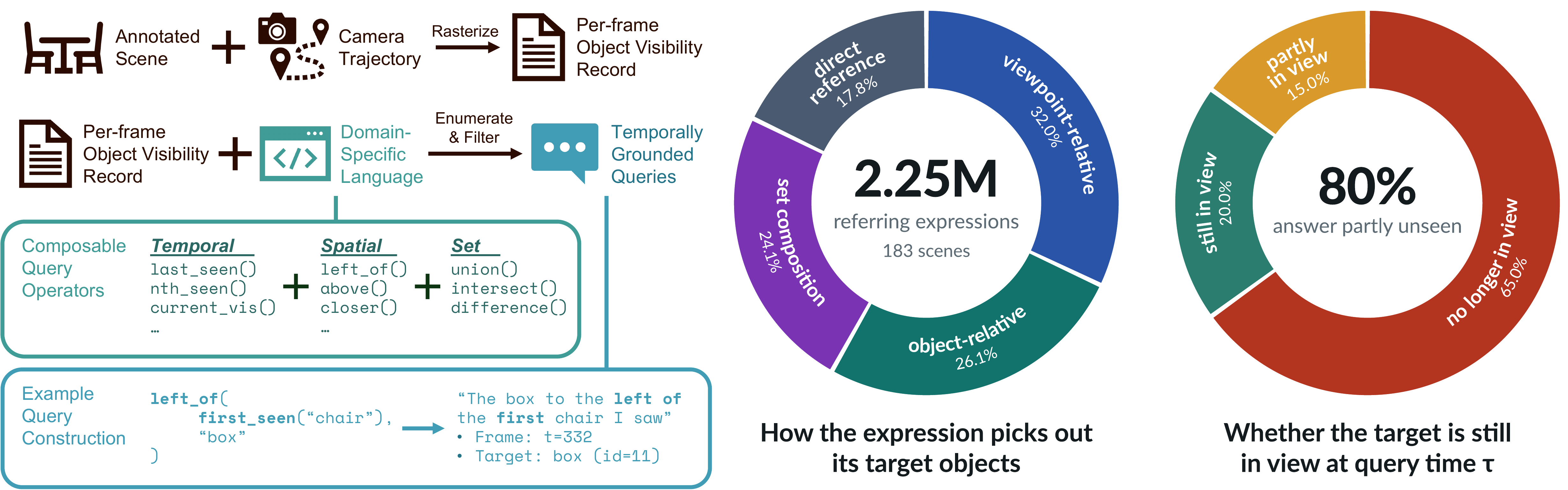}
  \caption{
    \textbf{\ours dataset.}
    We build a temporal-spatial grounding dataset from ScanNet++~\cite{yeshwanth2023scannet++} RGB sequences, camera poses, and instance-level 3D annotations.
    For each scene, we replay the camera trajectory and rasterize the annotated geometry to obtain per-frame object visibility records.
    A compositional domain-specific language (DSL) then operates over these records to generate timestamped queries combining temporal, camera-relative, spatial, and set-based references, which are verbalized into natural-language referring expressions.
    The resulting queries span diverse reference types and frequently target objects that are no longer fully visible at query time.
  }
  \vspace{-1em}
  \label{fig:dataset}
\end{figure*}

%% file: sec/3-dataset.tex
\section{\ours  Dataset and Task}
\label{sec:dataset}

We propose the streaming egocentric 3D visual grounding task (\task), where, given a sequence of egocentric observations, the model needs to resolve a timestamped query to identify and localize the referred object(s) in 3D.
Using only frames up to the query time $\tau$, the system identifies the set of target objects and provides 3D bounding boxes in scene coordinates (see \cref{fig:teaser}).
A key focus of our task is the inclusion of temporal references (e.g., ``the second chair I saw'') in addition to spatial references.
Tackling this task requires accumulating spatial information over observed frames and reasoning over both spatial and temporal axes.

Our grounding task requires information not provided by existing datasets: for a query issued at frame $\tau$, the ground-truth object instances must be defined using only the observations available up to $\tau$.
To this end, we present \textit{\ours}.
We construct \ours from ScanNet++~\cite{yeshwanth2023scannet++}, which provides high-fidelity scene reconstructions with instance-level annotations, registered RGB-D captures, and camera trajectories.
For each scene, we rasterize the annotated 3D mesh along the camera trajectory to record which object instances are visible in every frame (\cref{sec:visibility_recording}).
We then execute programs from a compositional query language over these visibility records (\cref{sec:query_dsl}), verbalize the programs into natural-language referring expressions (\cref{sec:verbalization}), and instantiate queries at timestamps where their answers become valid or change (\cref{sec:query_generation}).
\Cref{fig:dataset} illustrates this pipeline.

\subsection{Visibility Recording}
\label{sec:visibility_recording}

We first subsample the original 60 FPS videos to 6 FPS and determine which object instances are visible to the observer in each frame.
Given the camera pose, we rasterize the annotated ScanNet++ mesh to assign a triangle ID to each pixel, yielding a visibility mask for every object in the scene.
Because the mesh can be noisy (e.g., contain holes), we compare the rasterized depth with the sensor depth and discard pixels where they disagree.
We then compute each object's visible-area ratio by summing the areas of its visible rasterized triangles and dividing by its total surface area.

We mark an object as discovered only if it has either a visible-area ratio $\geq 10\%$ with a minimum pixel footprint of 1,000 pixels, or a visible-area ratio $\geq 50\%$.
After discovery, we use a lower threshold of $1\%$ visible area with hysteresis to record later sightings without flickering between visible and not visible.
We exclude structural categories such as walls, floors, and ceilings, and record each surviving object's visibility runs as a list of segments defined by their first and last frames.
These segments form the visibility record used by our query programs to determine what the observer has seen and when.
See \cref{sec:supp_visibility_details} for more details.

\input{tab/dsl}

\subsection{Domain Specific Language for Query Programs}
\label{sec:query_dsl}

We generate queries by constructing executable programs in a domain-specific language (DSL) that operates on the visibility record.
Each program specifies how a referent is identified from the observer's history, separating the reference logic from its natural-language realization.
A program is evaluated at an observation prefix $t_p$, which determines what the observer has seen and therefore which objects are available for reference.
Only objects discovered at or before $t_p$ can be selected.
Executing a program at a given observation prefix yields the ground-truth object instance or instances satisfying its reference logic.

\mypara{Operators.}
Our DSL contains 22 operators organized around three complementary forms of reference: \emph{observation history}, \emph{egocentric relationships}, and \emph{allocentric structure}.
Illustrative programs are shown in \cref{tab:dsl_examples} and a complete list is in the supplement.
Operators can be composed recursively, allowing the output of one program to serve as the input of another.
In practice, we limit generation to programs of depth $\leq 2$ to keep the search space tractable.

\mypara{Spatial reference frames.}
We evaluate each spatial relation in the reference frame appropriate to its meaning.
Allocentric relations such as \texttt{Above} and \texttt{Below} use the gravity-aligned world frame and depend only on scene geometry.
Egocentric depth relations instead use the observer's position: \texttt{CloserThan} and \texttt{FartherThan} compare horizontal distance from the camera, while \texttt{Between} and \texttt{Behind} also require the candidate to lie in the direction from the observer toward the anchor.
For lateral relations, ``left'' and ``right'' depend on the viewpoint from which the objects were observed.
We use the current camera pose when all objects are visible at $t_p$ and otherwise use a viewpoint where the observer saw the anchor and candidate together.
For example, ``the table to the left of the first chair that appeared'' is evaluated from a previous viewpoint where the chair and table were seen together.
See \cref{sec:supp_dsl_details} for more details.

\mypara{Answer multiplicity.}
Programs may return a set of objects or an ``any-of'' selection.
For a set, such as ``the chairs currently visible,'' all matching instances must be grounded.
For an any-of case, such as two chairs first observed in the same frame, either instance is valid.
(See \cref{sec:supp_dsl_details}.)

\subsection{Verbalization}
\label{sec:verbalization}

The executable programs cannot be used directly as grounding queries.
We convert each program into a natural-language referring expression using multiple templates for each operator.
For composed programs, the verbalizer follows the program structure and tracks whether each intermediate result is singular or plural, allowing expressions such as ``the table to the left of the visible chairs.''
We sample templates reproducibly.
See \cref{sec:supp_verbalization_details} for more details.

\input{tab/stats}

\subsection{Query Generation}
\label{sec:query_generation}

We generate queries directly along each egocentric stream.
After a 6 s warm-up, we run generation every 2 s over the current observation prefix and construct programs from objects observed so far.
The available programs grow with the observation history: a category cannot be referenced before one of its instances has been discovered, and a composed program becomes available only once its anchor can be resolved.
At each step, we first construct atomic selectors and then compose relational and set operators up to the maximum program depth.
We sample programs under a fixed budget at each depth and re-evaluate sampled programs at later steps to detect when a program begins to denote a different answer.

\mypara{Filtering.}
Not every executable program produces a useful referring expression.
We discard programs that resolve to no object, return more than five objects, contain redundant operations, or cannot be expressed naturally.
For example, a set operation is redundant when one operand does not change its result.
See \cref{sec:supp_query_generation_details} for more filtering rules.

\mypara{Query emission.}
Re-evaluating the same program throughout a trajectory would produce many nearly identical queries, since its answer often remains unchanged over time.
We emit a query when the program first becomes valid, when its answer changes, or after it has remained unchanged for 5 s.
The first two conditions capture when a reference becomes possible and when new observations change what it denotes; the final condition samples stable references at different points along the trajectory.
To limit repeated queries from the same program, the interval between unchanged-answer emissions doubles after each repeat, while answer changes are emitted at most once every 5 s per program.

\mypara{Balancing.}
Generation is deliberately permissive, producing 9.9M raw queries that are skewed toward common operator families and larger scenes.
We balance each dataset split independently across operator families, scenes, target visibility, and time out of view.
We use six target groups with proportions 20/15/15/20/20/10: 20\% have all targets currently visible, 15\% mix visible and remembered targets, and the remaining four groups have only remembered targets last seen within 2 s, 2--10 s, 10--60 s, or more than 60 s, respectively.
The final size of 2.25M queries is the largest for which all six groups can be filled at these proportions.
This forms the final balanced \ours dataset; further sampling details are provided in \cref{sec:supp_query_generation_details}.

\subsection{Dataset Statistics}
\label{sec:dataset_stats}

\Cref{fig:dataset} and \Cref{tab:stats} summarize our dataset.
Our dataset contains 2.25M referring expressions across 183 ScanNet++ scenes, covering 12.1 hours of video and 21{,}331 object instances from 1{,}366 categories.
We split the scenes into 100/13/70 train/val/test sets, so no test-scene geometry or trajectory is seen during training.
We allocate 70 scenes to the test set to support reliable evaluation across operator families, visibility conditions, and fine-grained subgroups.
The queries exercise all 22 DSL operators and are predominantly compositional: 82\% compose two or more operators, and 48\% combine two of observation history, egocentric relationships, and allocentric structure in the same expression.
Queries resolve to 1.6 targets on average, with 42\% referring to multiple objects.
A central property of the dataset is that grounding often requires memory rather than only the current view.
By design, 65\% of queries have no visible targets, while a further 15\% mix visible and remembered targets. 
Among queries whose targets are all remembered, 46\% include a target last seen more than ten seconds earlier, and 15\% include one last seen more than a minute earlier.

%% file: tab/dsl.tex
\begin{table}[t]
    \centering
    \footnotesize
    \setlength{\tabcolsep}{3pt}
    \renewcommand{\arraystretch}{1.08}
    \begin{tabularx}{\linewidth}{@{}>{\raggedright\arraybackslash}p{0.57\linewidth}>{\raggedright\arraybackslash}X@{}}
        \toprule
        \textbf{Example program} & \textbf{Referring expression} \\
        \midrule
        \multicolumn{2}{@{}l}{\emph{Observation history}} \\
        \texttt{FirstSeen(chair, t)} & the first chair that appeared \\
        \texttt{NthSeen(door, N=2, t)} & the second door I saw \\
        \texttt{MostRecentlySeen(mug, t)} & the mug I saw most recently \\
        \midrule

        \multicolumn{2}{@{}l}{\emph{Egocentric (observer-relative)}} \\
        \texttt{CurrentlyVisible(monitor, t)} & the monitor currently visible \\
        \makecell[l]{\texttt{LeftOf(table,}\\\texttt{\quad FirstSeen(chair, t), t)}} & the table to the left of the first chair that appeared \\
        \makecell[l]{\texttt{Between(bin,}\\\texttt{\quad LastSeen(door, t), t)}} & the bin between me and the last door to appear \\
        \midrule

        \multicolumn{2}{@{}l}{\emph{Allocentric (object-relative)}} \\
        \texttt{Above(lamp, The(desk, t), t)} & the lamp above the desk \\
        \makecell[l]{\texttt{NextTo(chair,}\\\texttt{\quad MostRecentlySeen(}\\\texttt{\qquad table, t), t)}} & the chair next to the table I saw most recently \\
        \makecell[l]{\texttt{Farthest(cabinet,}\\\texttt{\quad FirstSeen(chair, t), t)}} & the cabinet farthest from the first chair that appeared \\
        \midrule

        \multicolumn{2}{@{}l}{\emph{Set combinators}} \\
        \makecell[l]{\texttt{Difference(}\\\texttt{\quad CurrentlyVisible(}\\\texttt{\qquad chair, t),}\\\texttt{\quad NearestToCamera(}\\\texttt{\qquad chair, t))}} & the visible chairs that are not the closest to me \\
        \bottomrule
    \end{tabularx}
    \caption{
        \textbf{Illustrative programs from the \ours DSL.}
        We show a non-exhaustive selection of programs, illustrating how one program can serve as another's anchor and how they are verbalized.
    }
    \vspace{-2em}
    \label{tab:dsl_examples}
\end{table}

%% file: tab/stats.tex
\begin{table}
  \centering
  \small
  \resizebox{\linewidth}{!}{%
  \begin{tabular}{@{}lrrrr@{}}
    \toprule
                              & Train & Val & Test & Total \\
    \midrule
    Scenes                    & 100         & 13        & 70        & 183 \\
    Video length (hours)      & 6.4         & 0.8       & 4.8       & 12.1 \\
    Object instances          & 11{,}582    & 1{,}616   & 8{,}133   & 21{,}331 \\
    Referring expressions     & 1{,}202{,}906 & 165{,}340 & 879{,}994 & 2{,}248{,}240 \\
    \bottomrule
  \end{tabular}
  }
  \caption{\textbf{Dataset statistics.}
  Splits are scene-level; the 2.25M expressions cover 1{,}366 object categories,
  and 80\% of queries have at least one target outside the field of view when issued.}
  \label{tab:stats}
  \vspace{-1em}
\end{table}

%% file: sec/4-benchmark.tex
\section{Benchmark Setup}
\label{sec:benchmark}

\input{fig/results}

\subsection{Baselines}
\label{sec:baselines}

We evaluate five methods across four paradigms for grounding from egocentric observations: grounding via pointing using a VLM (Qwen 3.8-27B~\cite{qwen38}) operating directly on RGB observations, memory-free 3D grounding (Qwen3D~\cite{lin2026qwen3d}), adapted variants of VideoQA and grounding models with structured scene-graph memories (DAAAM~\cite{gorlo2026describe}, DirectMe~\cite{wang2026keep}), and a learned object-centric memory (MTU3D~\cite{zhu2025move}).

Each method is adapted to output a ranked list of candidate groundings and is evaluated using only observations available up to the query timestamp.
For methods that directly output candidate scores, candidates are ranked by their predicted scores.
For VLM-based methods that return node identifiers or points, we prompt the VLM to rank the outputs.
We provide method-specific details below.

\mypara{VLM pointing.}
We evaluate Qwen 3.8-27B~\cite{qwen38} as a general-purpose VLM operating directly on RGB observations.
We provide up to 64 frames from the observation prefix and uniformly subsample longer prefixes while always retaining the current frame.
Each frame is resized to 480$\times$360 and labeled with its capture time.
We ask the model to return a frame index and a 2D point for each predicted referent, then resolve each point to an object instance using per-frame ground-truth instance maps rasterized from the annotated mesh.
This constitutes a semi-oracle readout: the model receives neither camera pose nor depth, but ground-truth instance maps remove the need to recover a 3D object after selecting a point.
The baseline therefore tests whether a general-purpose VLM can identify referents directly from a bounded RGB observation history.

\mypara{Memory-free 3D grounding.}
Qwen3D~\cite{lin2026qwen3d} is an open-vocabulary 3D grounding model that predicts language-conditioned masks over a reconstructed point cloud.
We provide up to 128 posed RGB-D frames from the observation prefix.
For longer prefixes, we follow their implementation and select frames at a fixed stride from the start of the prefix.
From these frames, Qwen3D back-projects a point cloud and predicts 100 candidate masks in a single forward pass, each scored against the referring expression.
We evaluate the released 3B checkpoint zero-shot and retain the five highest-scored predictions as the predicted set.
Because the point cloud is reconstructed independently for every query, Qwen3D does not maintain state across the observation stream.
This baseline tests whether a memory-free 3D grounding model can resolve egocentric grounding queries from a bounded reconstruction of the available observations.

\mypara{Scene-graph memories.}
We adapt DAAAM~\cite{gorlo2026describe} and DirectMe~\cite{wang2026keep}, two recent methods that incrementally build structured spatial memories from egocentric observations.
Both use a VLM to reason over the resulting memories at query time; we use Qwen 3.8-27B for both.
DAAAM constructs a hierarchical 4D scene graph from posed RGB-D observations, with object nodes carrying geometric, semantic, and temporal attributes.
We query the graph state at the query timestamp and run its tool-using agent for up to eight rounds to return the target graph nodes.
DirectMe stores objects as fused 3D anchor points in a world-frame scene graph alongside the camera trajectory.
At query time, it presents the most relevant subgraph and keyframes to the VLM to select the target nodes.
For DirectMe, we compare its default use of estimated camera pose and monocular depth against two variants:
\textit{DirectMe-GT-P} replaces the estimated trajectory with ground-truth camera poses, while \textit{DirectMe-GT-PD} additionally replaces estimated depth with sensor depth.
These variants measure how pose and depth quality affect scene-graph construction and grounding.

\mypara{Object-centric memory.}
We adapt MTU3D~\cite{zhu2025move} as the learned grounding baseline.
Designed for embodied navigation and object search, MTU3D accumulates incoming RGB-D observations into an object-centric spatial memory bank.
Its grounding transformer selects either target objects for navigation or unknown regions for exploration.
We retain only the object-selection pathway, without the exploration component, and evaluate the released pretrained model zero-shot and after fine-tuning on our training set.
Each query uses only the memory accumulated up to its timestamp.

The original memory represents object appearance and geometry but does not explicitly encode the observation state required by our queries.
We therefore introduce three lightweight encoders: a \emph{viewpoint} encoder representing the direction and distance from the camera at query time to each remembered object, a \emph{recency} encoder representing current visibility and the time since the object's last observation, and a \emph{history} encoder representing when the object was first observed and how often it has been observed.
We add these encoders to MTU3D's object queries and fine-tune variants using each encoder individually and all three together (we call this \textit{EgoR-MTU3D}).
See \cref{sec:supp_mtu3d_details} for more details.

\input{tab/results}

\subsection{Metrics and Evaluation}
\label{sec:metrics}

Due to computational constraints, we evaluate on a fixed subset of 10{,}000 test queries subsampled proportionally across scenes and stratified by operator family and target-visibility class.
We report \textbf{Top-1 accuracy} and the \textbf{set F1 at bounding-box IoU of 0.25} between the predicted and ground-truth object instances, averaged across queries.
Methods that select objects or points produce their prediction sets directly.
For MTU3D, we retain objects scored above 0.5.
For Qwen3D, we retain the five highest-scored proposals.
Failed or malformed outputs receive a score of zero.

\mypara{Mapping predictions to object instances.}
We map each method's native outputs---memory tracks, scene-graph nodes, 3D proposals, or image points---to annotated ScanNet++ object instances before scoring.
Predictions with 3D extent are matched to the instance with the highest 3D bounding-box IoU, requiring an overlap of at least 0.25.
Image points are resolved through the pixel-to-instance maps from \cref{sec:visibility_recording} (see \cref{sec:supp_metrics_evaluation} for details).
By design, some DSL operators admit several interchangeable answers, such as two chairs first observed in the same frame (\cref{sec:query_dsl}).
Any-of queries are rare (95 of the 10{,}000 evaluated queries), so we exclude them from the F1 scores for simplicity.
We retain them for Top-1 accuracy and count a prediction as correct if its highest-ranked instance is any alternative.

\mypara{Coverage, full and selection evaluation.}
To assess whether grounding fails because the target object is missing from a method's candidate pool or due to incorrect selection of the target object, we evaluate the predictions under two settings.
We first define the \emph{coverage} of a method as the percentage of queries that can be answered by objects in the available candidate pool (the \emph{covered} set). 
For VLM pointing and Qwen3D, availability is determined by the annotated instances present in their input frames. For the other methods, it is determined by which ground-truth instances can be matched to their proposals, memory entries, or graph nodes.
In the \emph{full} setting, we consider the method as a whole, with the full ground-truth target set for every non-any-of query, with unavailable targets counting toward the false negatives.
In the \emph{selection} setting, we restrict the evaluation to queries for which the candidate pool includes at least one target object.
In cases of multiple GT targets, the GT target set is restricted to targets available in the candidate pool.
This aims to evaluate the ability of the grounding module to \emph{select} the correct object from the candidate pool.
Note that because the number of queries considered for each method can differ for the \emph{selection} setting, \fsys should be used for cross-method comparison.  
To diagnose the grounding and perception stages, the coverage (\cov) and \fcom should be considered together.

%% file: fig/results.tex
\begin{figure*}[t]
  \centering
  \includegraphics[width=\linewidth]{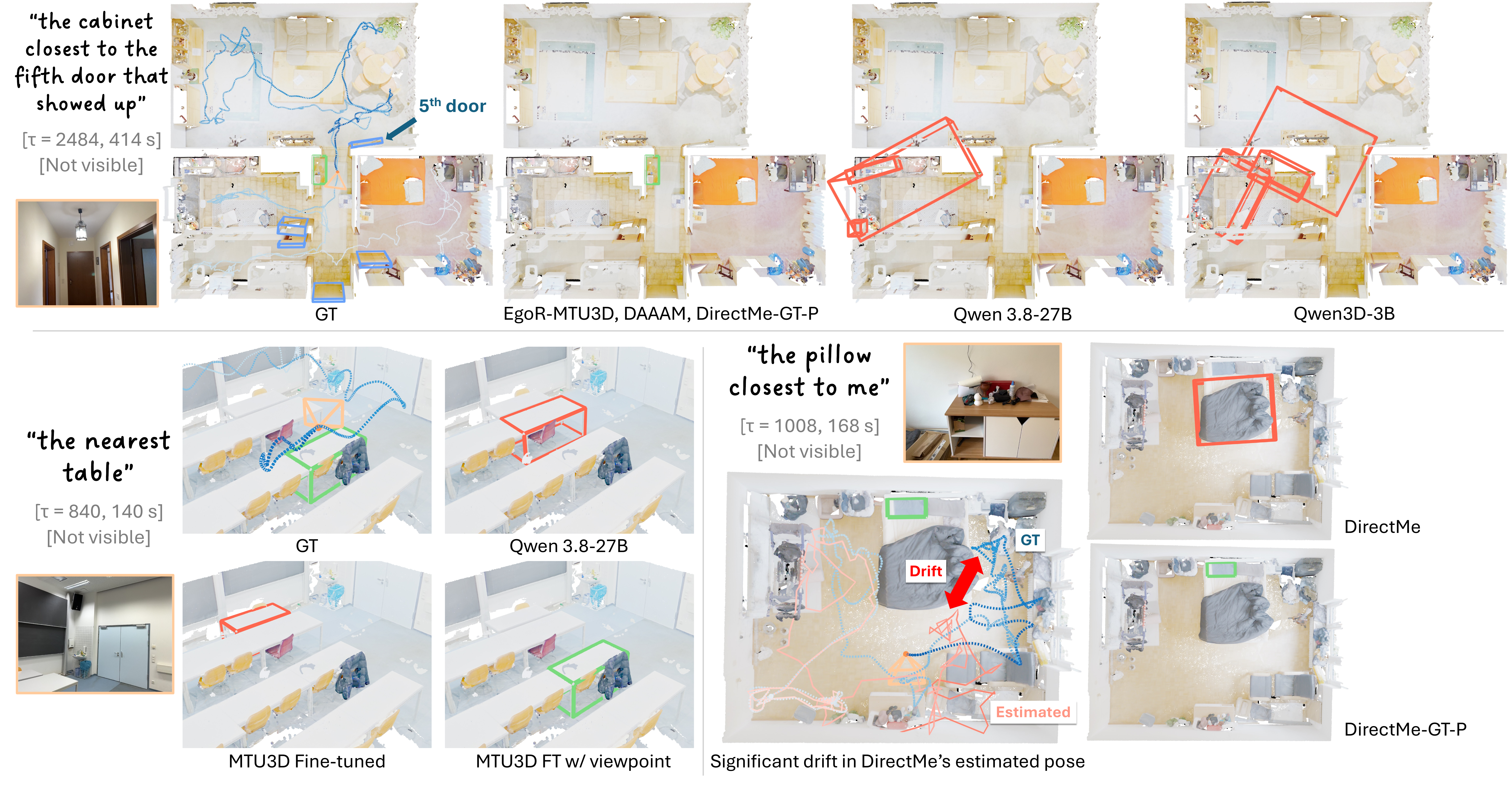}
  \vspace{-2.2em}
  \caption{
    \textbf{Qualitative examples.}
    Green boxes mark ground-truth or correct predictions, red boxes mark incorrect predictions, and blue annotations show ground-truth trajectories or relational anchors; all three example targets are out of view at query time $\tau$.
    \textbf{Top}: memory-based methods---EgoR-MTU3D, DAAAM, and DirectMe-GT-P---correctly recover the target for a compositional query over a 414-second observation history, while methods without persistent object memory fail.
    \textbf{Bottom left}: viewpoint encoding enables MTU3D to ground the remembered target table, whereas Qwen and fine-tuned MTU3D without the viewpoint encoder select distractors (other visible tables).
    \textbf{Bottom right}: DirectMe's estimated trajectory drifts from GT, so it misgrounds the pillow, while DirectMe-GT-P yields the correct target.
}
  \label{fig:results}
  \vspace{-0.3em}
\end{figure*}

%% file: tab/results.tex
\begin{table*}[t]
    \centering
    \footnotesize
    \setlength{\tabcolsep}{2.2pt}
    \begin{tabular*}{\textwidth}{@{}l@{\extracolsep{\fill}}cc rrrr rrr rr rrrr@{}}
        \toprule
        & & \multicolumn{4}{c}{\textbf{Overall}} & \multicolumn{9}{c}{\textbf{Selection F1 (\fcombf) by Operator Family}} \\
        \cmidrule(lr){3-6} \cmidrule(l){7-15}
        \textbf{Method} & \shortstack{\textbf{Pose / Depth}} & \textbf{Cov\%} & \fcombf & \fsysbf & \textbf{Top-1}
        & \shortstack{temp\\\tiny$n{=}5203$} & \shortstack{vis\\\tiny$n{=}2031$}
        & \shortstack{id\\\tiny$n{=}1544$} & \shortstack{egoD\\\tiny$n{=}2853$}
        & \shortstack{egoZ\\\tiny$n{=}1889$} & \shortstack{lat\\\tiny$n{=}1364$}
        & \shortstack{prox\\\tiny$n{=}752$} & \shortstack{sup\\\tiny$n{=}1868$}
        & \shortstack{set\\\tiny$n{=}2347$} \\
        \midrule
        \multicolumn{15}{l}{\emph{1.\ VLM Pointing\dag}} \\
        Qwen 3.8-27B~\cite{qwen38}          & --- / ---\,\dag & 99.1 & 12.2 & 12.1 & 13.2 & 11.8 & 16.4 & 17.4 & 11.0 & 11.1 &  7.9 & 13.6 &  9.2 & 18.8 \\
        \midrule
        \multicolumn{15}{l}{\emph{2.\ Memory-Free Grounding}} \\
        Qwen3D-3B~\cite{lin2026qwen3d}      & GT / Sens. & 95.9 & 10.0 &  9.6 & 12.0 &  9.0 & 11.1 & 12.0 & 10.2 & 11.5 &  9.2 & 13.0 &  8.1 & 10.3 \\
        \midrule
        \multicolumn{15}{l}{\emph{3.\ Structured Scene-Graph Memory}} \\
        DAAAM~\cite{gorlo2026describe}      & GT / Sens. & 77.7 & 10.4 &  7.9 & 11.6 &  9.6 & 11.4 & 13.0 & 10.8 & 11.9 &  6.9 & 11.9 &  9.0 & 11.3 \\
        DirectMe~\cite{wang2026keep}        & Est. / Est. & 31.4 &  1.7 &  0.5 &  0.7 &  1.7 &  2.3 &  1.3 &  1.3 &  1.3 &  1.6 &  2.7 &  2.2 &  1.5 \\
        DirectMe-GT-P                       & GT / Est.  & 62.6 & 11.5 &  6.7 &  8.4 & 10.0 & 14.6 & 14.4 & 11.3 & 11.4 &  8.6 &  9.7 &  9.4 & 13.0 \\
        DirectMe-GT-PD                      & GT / Sens. & 73.0 & 12.7 &  8.7 & 10.9 & 11.1 & 15.2 & 15.3 & 13.5 & 11.7 & 10.2 & 14.0 &  8.0 & 14.9 \\
        \midrule
        \multicolumn{15}{l}{\emph{4.\ Object-Centric Memory}} \\
        MTU3D~\cite{zhu2025move} zero-shot  & GT / Sens. & 68.3 &  2.8 &  1.8 & 10.2 &  2.1 &  2.9 &  4.6 &  2.1 &  2.1 &  1.5 &  2.2 &  2.1 &  2.2 \\
        MTU3D fine-tuned                    & GT / Sens. & 68.3 & 15.9 & 10.1 & 17.9 & 14.5 & 19.2 & 22.6 & 15.6 & 16.9 & 12.2 & 15.6 & 10.6 & 20.6 \\
        \quad w/ history enc.               & GT / Sens. & 68.3 & 17.8 & 11.3 & 18.1 & 16.3 & 21.4 & 24.5 & 17.7 & 19.7 & 13.0 & 15.8 & 11.8 & 22.4 \\
        \quad w/ recency enc.               & GT / Sens. & 68.3 & 18.0 & 11.5 & 18.9 & 16.2 & 24.2 & 23.3 & 16.4 & 20.5 & 12.9 & 16.8 & 11.5 & 21.8 \\
        \quad w/ viewpoint enc.             & GT / Sens. & 68.3 & 19.7 & 12.6 & 20.9 & 17.3 & 24.4 & 25.3 & 20.6 & 24.8 & 12.3 & 20.2 & 11.7 & 23.4 \\
        EgoR-MTU3D                          & GT / Sens. & 68.3 & \textbf{22.2} & \textbf{14.1} & \textbf{22.5} & \textbf{20.0} & \textbf{27.9} & \textbf{27.0} & \textbf{23.0} & \textbf{27.4} & \textbf{15.1} & \textbf{20.7} & \textbf{13.8} & \textbf{26.5} \\
        \bottomrule
    \end{tabular*}
    \vspace{-1em}
    \caption{
        \textbf{Grounding performance on 10,000 test queries.}
        Full system F1 (\fsys) evaluates the complete pipeline, whereas Selection F1 (\fcom) conditions on target availability; Cov\% reports this availability.
        Operator-family columns report \fcom for temporal (\emph{temp}), visibility (\emph{vis}), identity (\emph{id}), egocentric distance (\emph{egoD}), egocentric depth (\emph{egoZ}), lateral (\emph{lat}), proximity (\emph{prox}), relational-superlative (\emph{sup}), and set-operation (\emph{set}) queries.
        EgoR-MTU3D performs best, reaching 22.2 \fcom and 14.1 \fsys, although its 68.3\% coverage highlights incomplete object memory as a major bottleneck.
        \dag~The VLM uses a semi-oracle readout based on GT instance maps.
    }
    \label{tab:results}
    \vspace{-1.8em}
\end{table*}

%% file: sec/5-result.tex
\section{Results}
\label{sec:results}

\Cref{tab:results} reports \cov, \fsys, \fcom, and \topone for each method.
The operator-family columns report \fcom and are non-exclusive: a compositional query contributes to every family appearing in its program.
\Cref{fig:results} shows qualitative examples from the evaluated methods.

\mypara{EgoRecall is a challenging task.}
Overall system performance (\fsys) is very low for all methods.
The best method is EgoR-MTU3D at 14.1, followed by the semi-oracle VLM at 12.1.
Interestingly, scene-graph memory methods (DAAAM, DirectMe) are mostly outperformed by the memory-free Qwen3D-3B.

\mypara{Remembering previously observed targets is hard.}
We classify a query as \emph{visible} when all targets are currently visible, and \emph{remembered} when all targets were observed but have left the current view.
Comparing \fsys for visible vs remembered, EgoR-MTU3D drops 16.8 $\rightarrow$ 11.8, VLM 14.6 $\rightarrow$ 10.6, and DirectMe-GT-PD 11.0 $\rightarrow$ 7.7.
\Cref{fig:results} shows some challenging queries requiring remembering.

\mypara{Perception is a bottleneck for grounding.}
Memory-based methods are highly sensitive to perception failures.
For example, DirectMe with estimated pose and depth has 31.4 \cov and 0.5 \fsys but GT pose and depth raise performance significantly to 73.0 \cov and 8.7 \fsys.

\mypara{Different methods fail at different stages.}
Since grounding can be a multi-stage process (perceive, store, select), methods can fail at different stages.
Methods that do not use memory to store perceived objects (VLM pointing and Qwen3D) `see' nearly all targets (\cov 99.1 and 95.9) but have low selection scores (\fcom 12.2 and 10.0).
In contrast, memory-based methods (DAAAM, DirectMe, MTU3D) may fail to store the correct object, with about 20\% to 30\% of queries having no target in the candidate set.
For instance, DirectMe-GT-PD only retains at least one target for 73.0\% of queries, and MTU3D for 68.3\%.
Compared with the memory-free models, the memory-based models have a larger gap between \fcom (grounding performance with queries limited to targets being in the candidate set) and \fsys (end-to-end grounding performance including perception and memory failures).
This suggests that by improving the memory module and coverage for MTU3D, we can achieve a higher performance.

\mypara{Fine-tuning with in-domain data helps.}
MTU3D itself uses a strong 3D vision-language model (PQ3D) as a backbone and adds a memory module to adapt it for embodied navigation.
Embodied navigation requires similar grounding capabilities to our setting, but MTU3D's zero-shot performance is very poor (2.8 \fcom and 1.8 \fsys).
Fine-tuning with in-domain data helps (15.9 \fcom and 10.1 \fsys).

\mypara{\ours DSL provides fine-grained diagnosis.}
Due to the diversity of spatial and temporal queries it is important to analyze what a method is good at and what it is not.
For example, overall \fcom for MTU3D shows encoders help in aggregate (domain fine-tuned 15.9, history enc. 17.8, recency enc. 18.0, viewpoint enc. 19.7, EgoR-MTU3D 22.2).
Analysis of performance by DSL operator family provides more insight.
Egocentric depth queries (\emph{egoZ}), which require knowing positions relative to the camera, benefit from the viewpoint encoder (16.9 \fcom $\rightarrow$ 24.8).
Lateral relations (\emph{lat}) are trickier as they involve understanding whether something is to the left or right of something else when they are co-observed, and depend on viewpoint as well.
Thus, performance only improves meaningfully with all three encoders (12.2 \fcom $\rightarrow$ 15.1) while individual encoders alone do little (history 13.0, recency 12.9, viewpoint 12.3).

%% file: sec/5z-application.tex
\input{fig/aria}

\mypara{\ours enables practical streaming egocentric grounding.}
\Cref{fig:aria} demonstrates an application of streaming egocentric 3DVG.
We feed EgoR-MTU3D a video captured using Aria glasses~\cite{engel2023project} and ask it to ground an object that is out of view at query time.
By query time, the user has been wearing the glasses for 24 minutes while moving through a multi-room apartment, and the space has been continuously observed and mapped into over 2,000 object tracks.
The target has been out of view for 76 seconds, during which the user walked into another room.
The model successfully grounds the target in 3D, which can be used to provide exact guidance to the user for locating the object.

%% file: fig/aria.tex
\begin{figure}[t]
  \centering
  \includegraphics[width=\linewidth]{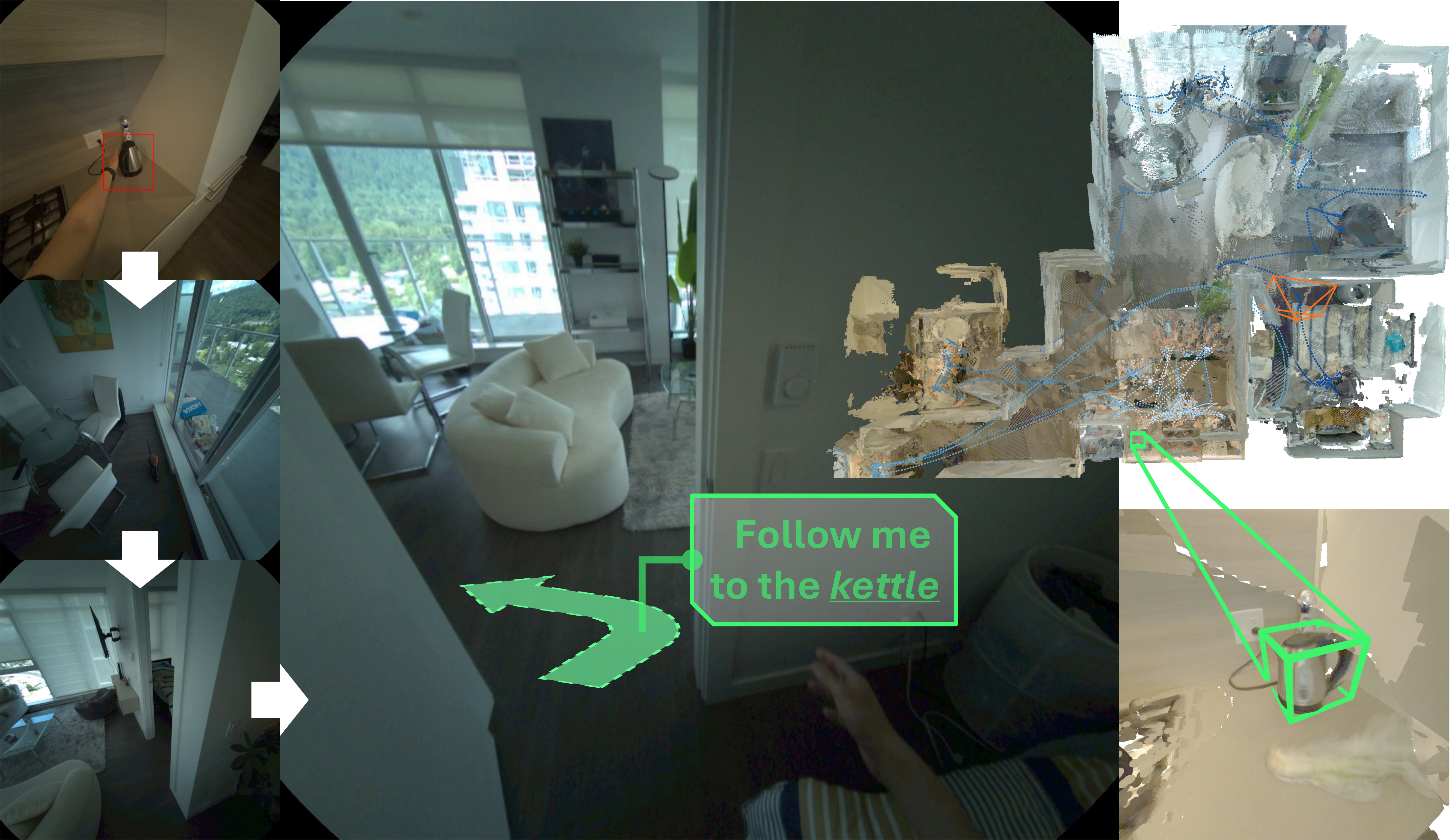}
  \vspace{-1.5em}
  \caption{
    \textbf{Streaming egocentric 3DVG demo on Aria glasses.}
    We feed EgoR-MTU3D a video captured from Aria glasses and ask it to ground an object that is out of view at query time (``the kettle I used to boil water'').
    The model successfully grounds the target in 3D, which can be used to guide the user to the target's location.
  }
  \vspace{-1.5em}
  \label{fig:aria}
\end{figure}

%% file: sec/6-conclusion.tex
\section{Conclusion}
\label{sec:conclusion}

We introduced \task, the task of streaming egocentric 3D visual grounding.
To support this task, we constructed a benchmark of 2.25M timestamped queries generated from executable programs over observation history, egocentric relationships, and allocentric structure.
We systematically evaluated representative VLM-, 3D-, and memory-based grounding methods.
Existing methods are far from solving the task, with the strongest complete system reaching only 14.1 F1.
Explicit representations of observation history and camera-relative relations improve grounding, but targets that must be remembered from earlier observations remain substantially harder than those currently visible.
Our results highlight two complementary challenges: maintaining a sufficiently complete memory of previously observed objects, and reasoning about when and from where those objects were encountered.
We hope \ours provides a foundation for 3D grounding systems that reason not only about \emph{what} and \emph{where}, but also about \emph{when} and \emph{from where}.

\mypara{Limitations.}
Our queries are generated from executable programs and template-based verbalization, which does not capture the full diversity of human referring language.
The current benchmark also assumes static scenes, isolating observation-dependent reasoning from changes in the world.
Extending \ours to human-authored language and dynamic environments is an important future direction.

%% file: sec/6z-acknowledgement.tex
\section*{Acknowledgments}
\label{sec:ack}

This work was funded in part by a Canada Research Chair, NSERC Discovery Grants, and enabled by support from the \href{https://alliancecan.ca/}{Digital Research Alliance of Canada}, and an NVIDIA Academic Grant Award.
We thank Austin T. Wang, Denys Iliash, and Weikun Peng for helpful feedback and discussions.

%% file: sec/X-supplement.tex
\clearpage
\maketitlesupplementary
\appendix

\noindent
We provide additional details on our data generation pipeline in \cref{sec:supp_generation_details}, details on the baselines we benchmark in \cref{sec:supp_benchmark_details}, additional analysis of the benchmark results in \cref{sec:supp_analysis}, and the VLM prompts used for relevant baselines in \cref{sec:supp_prompts}.

\input{sec/X1-details}
\input{sec/X2-analysis}

\input{sec/X3-prompts}

%% file: sec/X1-details.tex
\section{Additional Details for Data Generation}
\label{sec:supp_generation_details}

We provide additional details on our data generation pipeline below, including visibility recording (\cref{sec:supp_visibility_details}), DSL relations and any-of query answers (\cref{sec:supp_dsl_details}), verbalization (\cref{sec:supp_verbalization_details}), and query generation (\cref{sec:supp_query_generation_details}).

\subsection{Visibility Recording}
\label{sec:supp_visibility_details}

\mypara{Depth consistency.}
We rasterize at the native $1920 \times 1440$ resolution of the frames.
A pixel is discarded when its rasterized depth $d_r$ and sensor depth $d_s$ satisfy $|d_r - d_s| > \max(0.5\,\mathrm{m},\ 0.15\,d_r)$.
The test is two-sided: a rendered surface far behind the sensor reading means the mesh has a hole there, and a rendered surface far in front of it means annotated geometry protrudes into free space.
Pixels without a sensor reading are kept.

\mypara{Smoothing.}
After an object is discovered, contiguous runs of frames with visible-area ratios $\geq 0.5\%$ are kept in their entirety if they contain at least one frame with a ratio $\geq 1\%$.
Two runs separated by a single frame are merged if the gap frame has nonzero visible area, and segments shorter than two frames are discarded.
Objects visible in fewer than two frames are dropped.

\mypara{Label filtering.}
We keep only labels in the ScanNet++ instance-class list, and drop structural categories such as walls, floors, and ceilings.
We additionally drop the label \emph{structure}, the catch-all labels \emph{object} and \emph{objects}, and 59 misspelled labels.

\input{fig/families}

\subsection{DSL Relations and Any-Of Query Answers}
\label{sec:supp_dsl_details}

\mypara{DSL operators.}
Here is the complete list of 22 operators:
\begin{itemize}
    \setlength\itemsep{0em}
    \item Observation-history operators identify objects by when they were observed, including appearance order (\texttt{FirstSeen}, \texttt{LastSeen}, \texttt{NthSeen}), defined by the frame of first discovery, and sighting recency (\texttt{MostRecentlySeen}, which selects the out-of-view instance with the most recent last sighting).
    For \texttt{NthSeen}, we use $2 \leq N \leq 5$, since $N = 1$ is \texttt{FirstSeen}.
    \item Egocentric operators identify objects relative to the observer through current visibility, camera distance, lateral position, and depth (\texttt{CurrentlyVisible}, \texttt{NearestToCamera}, \texttt{FarthestFromCamera}, \texttt{LeftOf}, \texttt{RightOf}, \texttt{CloserThan}, \texttt{FartherThan}, \texttt{Between}, \texttt{Behind}).
    Except for \texttt{CurrentlyVisible}, these operators range over all objects observed up to $t_p$, including objects outside the current field of view.
    For \texttt{CurrentlyVisible}, we additionally require at least 300 visible pixels at the query frame.
    \item Allocentric operators instead express observer-independent spatial relations between objects (\texttt{Above}, \texttt{Below}, \texttt{NextTo}, \texttt{Nearest}, \texttt{Farthest}).
    \item A definite selector, \texttt{The}, handles categories with a single observed instance, while \texttt{Intersection}, \texttt{Union}, and \texttt{Difference} combine target sets into more complex expressions.
\end{itemize}
Below, we describe how the operators are implemented to determine the ground truth answer for a query program.

\mypara{Distance relations.}
Objects are represented by their annotated oriented bounding boxes.
Let $c_o$ be the box centroid of object $o$, $p_\tau$ be the camera position at the query frame, and $\mathrm{dist}(\cdot,\cdot)$ be the shortest Euclidean distance between two boxes, between two points, or between a point and a box.
We say an object $o_i$ is \texttt{NextTo} an anchor object $o_a$ if $\mathrm{dist}(o_i, o_a) \leq 0.5\,\mathrm{m}$.
An object $o_i$ is \texttt{NearestToCamera} or \texttt{FarthestFromCamera} if it minimizes or maximizes $\mathrm{dist}(p_\tau, o_i)$ among all candidates.
Similarly, \texttt{Nearest} and \texttt{Farthest} select the closest or farthest object to an anchor, using $\mathrm{dist}(o_i, o_a)$.

\mypara{Egocentric depth relations.}
For depth relations relative to the camera, we only consider the 2D planar distance from the camera to an object, ignoring the vertical component.
We define the planar distance from the camera to an object as $d_{2D}(o) = \mathrm{dist}(\mathrm{xy}(c_o), \mathrm{xy}(p_\tau))$, where $\mathrm{xy}(\cdot)$ projects a 3D point to the ground plane.
An object $o_i$ is \texttt{CloserThan} or \texttt{FartherThan} an anchor $o_a$ if $d_{2D}(o_a) - d_{2D}(o_i) > m(o_a, o_i)$ or $d_{2D}(o_i) - d_{2D}(o_a) > m(o_a, o_i)$, respectively, with a size-relative margin
\[
m(o_a, o_i) = 0.05\,\mathrm{m} + 0.25 \cdot \max(h_a, h_i),
\]
where $h_o$ is half the longest extent of $o$.
An object $o_i$ is \texttt{Between} an anchor $o_a$ if it is positioned between the anchor and the camera, and lies within a $15^\circ$ cone around the horizontal direction from the camera to the anchor.
\texttt{Behind} is defined analogously for objects beyond the anchor.
Both operators enforce the corresponding depth-ordering condition above, including the size-relative margin $m(o_a,o_i)$.

\mypara{Vertical relations.}
Let $z_{\min}(o)$ and $z_{\max}(o)$ be the minimum and maximum coordinates of object $o$ along the gravity axis.
An object $o_i$ is \texttt{Above} an anchor $o_a$ if it satisfies three conditions: $z_{\min}(o_i) \geq z_{\max}(o_a) - 0.05\,\mathrm{m}$ (the object is higher than the anchor with a small tolerance), $z_{\min}(o_i) - z_{\max}(o_a) \leq 3\,\mathrm{m}$ (the object is not too far above the anchor), and $z_{\max}(o_i) > z_{\max}(o_a)$ (the object extends above the anchor).
We also require $o_i$ and $o_a$ to be stacked: at least 70\% of the smaller object's ground-plane footprint must lie inside the larger footprint (padded by $0.05\,\mathrm{m}$).
\texttt{Below} is defined analogously, with the roles of $o_i$ and $o_a$ reversed.

\mypara{Lateral relations.}
To determine whether an object is to the left or right of an anchor, we first need to choose a reference frame in which to evaluate the relation.
We use the current camera pose at the query frame $t_p$ if all objects involved are visible.
Otherwise, we use the pose at the most recent frame where every object has a visible-area ratio of at least 1\%.
If no such frame exists, we fall back to picking the frame that best observes all objects without the 1\% threshold.
In the chosen camera frame, an object $o_i$ is \texttt{LeftOf} an anchor $o_a$ if it satisfies the following conditions:
\begin{enumerate}
    \item Both objects are in front of the camera, i.e.,
    $z_{\mathrm{cam}}^{\min}(o_i), z_{\mathrm{cam}}^{\min}(o_a) \geq 0.05\,\mathrm{m}$,
    where $z_{\mathrm{cam}}^{\min}(\cdot)$ is the minimum camera-frame depth of the box corners;
    \item The pair does not differ significantly in depth or height, i.e.,
    $|\Delta x_{\mathrm{cam}}| \geq 1.2\,|\Delta z_{\mathrm{cam}}|$
    and $|\Delta z_{\mathrm{world}}| \leq d_{\mathrm{XY}}$,
    where the differences are between box centroids, $\Delta z_{\mathrm{world}}$ is the difference in world-frame height, and $d_{\mathrm{XY}}$ is their horizontal distance in the world-XY plane;
    \item $o_i$'s projected image extent lies to the left of $o_a$'s projected image extent within a small tolerance, i.e.,
    $u^{\max}(o_i) \leq u^{\min}(o_a) + 0.03$,
    where $u^{\max}(\cdot)$ and $u^{\min}(\cdot)$ are the maximum and minimum values of $u=x_{\mathrm{cam}}/z_{\mathrm{cam}}$ over the box corners, allowing a small overlap between the projected extents; and
    \item The objects are close enough, i.e.,
    $\mathrm{dist}(o_i, o_a) \leq 5\,\mathrm{m}$.
\end{enumerate}
These conditions ensure that the objects are both visible, roughly aligned in depth and height, and clearly separated in the horizontal direction.
\texttt{RightOf} is defined analogously, with the roles of $o_i$ and $o_a$ reversed.

When an anchor expression returns multiple objects, \texttt{Above}, \texttt{Below}, \texttt{NextTo}, \texttt{CloserThan}, and \texttt{FartherThan} must hold for every anchor.
\texttt{Nearest} and \texttt{Farthest} minimize or maximize the distance to the nearest anchor, excluding self-matches.
For \texttt{LeftOf} and \texttt{RightOf}, all anchors and the candidate share one reference frame; the directional conditions apply to every anchor, while the 5\,m distance bound applies to the nearest anchor.

\mypara{Any-of queries.}
A query may admit multiple valid object instances either because the referring expression denotes a set or because the underlying program produces a tie.
Ties arise when several instances share a discovery frame under \texttt{FirstSeen}, \texttt{LastSeen}, or \texttt{NthSeen}, or share a last sighting under \texttt{MostRecentlySeen}.
We denote such queries as \emph{any-of} queries, and any instance in the tie is a valid answer.
During evaluation, any-of queries are excluded from set-level F1, but remain in the top-1 metric, which counts a prediction as correct if it falls within the any-of set.

\subsection{Verbalization}
\label{sec:supp_verbalization_details}

We define 54 templates over the 22 operators and sample among them reproducibly.
We use a second set of 38 predicate templates to verbalize the second operand of an \texttt{Intersection} or \texttt{Difference}.
For \texttt{Intersection(A, B)}, the program returns the object instances in both operands.
The verbalizer uses one operand as the main referring phrase and adds the other as a constraint.
For example, the intersection of \texttt{CurrentlyVisible(chair)} and \texttt{FirstSeen(chair)} becomes ``the visible chair that is also the one I saw first.''
For \texttt{Difference(A, B)}, the program returns the instances in the first operand but not the second, and the verbalizer renders the second operand as an exclusion.
For example, the difference between \texttt{CurrentlyVisible(chair)} and \texttt{NearestToCamera(chair)} becomes ``the visible chairs that are not the closest to me.''
For \texttt{Union(A, B)}, the program returns each instance in either operand once.
The verbalizer retains both complete referring phrases and joins them with ``and,'' as in ``the chairs currently visible and the chair that showed up first.''

\subsection{Query Generation}
\label{sec:supp_query_generation_details}

\mypara{Program sampling.}
Generation is seeded independently for each scene, so processing scenes in a different order produces the same queries.
Because the number of possible compositions grows rapidly, we use a fixed sampling budget at each generation step (500 programs per depth for the atomic and relational operators, plus 350 intersection or difference programs and 150 union programs).
We balance this sampling across operator families and object categories so that common cases do not dominate the active program pool.
We maintain two pools of sampled programs.
Programs that have not yet emitted a query occupy a bounded pool, with capacities per operator family and depth derived from $1.5\times$ the per-step sampling budgets.
After their first emission, programs move to a persistent pool where newly sampled programs do not displace them.
Both pools are re-evaluated at later generation steps to check for possible emission or re-emission.

\mypara{Filtering.}
A relation or visibility operator is uninformative if its category has more than one observed instance and it selects them all.
We discard programs whose outermost operator is uninformative.
We also discard programs that use an any-of ordinal selection as a relational anchor or union operand, apply \texttt{Between} or \texttt{Behind} to a multi-object anchor, or produce a tie containing every observed instance of a category.
We apply these three checks recursively and discard any program containing an invalid sub-program.

\mypara{Balancing.}
We balance each dataset split independently with a deterministic sampling procedure.
Set operations and relational superlatives dominate the sampling pool, so we keep at most two queries per program: its first emission and one repeat.
We prefer a repeat with a different target-visibility state and otherwise choose one that is well separated in time; all other operator families keep every emission.
We then sample from (operator family, scene) groups in round-robin order to fill the target-visibility groups to the desired proportions.
To prevent any single operator family or scene from dominating, we impose soft caps of 20\% per family and per scene within each target-visibility group.
We progressively increase both caps by a factor of 1.5 when the remaining quota cannot be filled under the current caps.

\input{tab/supp_operators}

\section{Additional Details for Benchmarking}
\label{sec:supp_benchmark_details}

We provide additional details on the baselines we benchmark, including their configurations and any modifications made to adapt them to our task.
\Cref{fig:families} illustrates the four baseline families evaluated in our benchmark.
Every query-time VLM call uses Qwen 3.8-27B in FP8 with built-in reasoning disabled, at temperature 0 except for DAAAM's structured-answer retries, which use 0.3 to avoid repeating the same failure.
Scene-graph construction uses each method's own models: DAM-3B for DAAAM's object descriptions and Qwen3-VL-2B for DirectMe's room tags.

\subsection{VLM Pointing and Qwen3D}
\label{sec:supp_vlm_qwen3d_details}

\mypara{VLM pointing.}
For a query at $\tau$, the model receives $K = \min(64, \tau + 1)$ image frames chosen at the indices $\mathrm{round}(\mathrm{linspace}(0, \tau, K))$.
Frames are downscaled to $480 \times 360$.
The answer is capped at 1{,}024 output tokens and parsed as JSON.
A response that fails to parse after two retries is treated as a miss.
Each returned point $(k, x, y)$ is resolved through the instance map of the $k$-th shown frame at pixel $(\lfloor y H \rfloor, \lfloor x W \rfloor)$.
Points that land on unannotated pixels are dropped.
See \cref{sec:supp_qwen_prompts} for the prompt we use.

\mypara{Qwen3D.}
We feed Qwen3D a maximum of 128 frames.
Following their implementation, the frames are chosen at a fixed stride $f = \lfloor L / 128 \rfloor$ for a prefix of $L > 128$ frames, giving the frames at indices $0, f, \ldots, 127f$.
Frames are downscaled to $640 \times 480$ before being passed to the model.

\subsection{DAAAM and DirectMe}
\label{sec:supp_daaam_directme_details}

\mypara{DAAAM.}
We run DAAAM's scene-graph construction at 6\,FPS on downscaled $640 \times 480$ frames.
For the tool-using agent rounds, we adjust the \texttt{get\_objects\_in\_radius} tool to cap the number of returned objects at 20 and set the radius to 1--8\,m for our indoor scenes.
The eight agent rounds consist of four tool-using rounds interleaved with four reasoning rounds.
We stop early once the agent commits to an answer, then ask it to return the identifiers of the scene-graph nodes.
See \cref{sec:supp_daaam_prompts} for the prompts we use.
Each agent call is limited to 1{,}024 output tokens.
Nodes with a 3D box are mapped to ground-truth object instances by axis-aligned IoU, and nodes carrying only a point are mapped by containment (\cref{sec:supp_metrics_evaluation}).

\mypara{DirectMe.}
The method consumes one frame per second with each frame downscaled to $504 \times 378$, matching the processing size of its depth-prediction model (Depth Anything 3~\cite{lin2025depth}).
We mostly follow the original implementation, with a few modifications to adapt it to our task.
We set the depth model to run in chunks of 60 frames due to memory constraints.
The original implementation uses a 32-token output cap for the VLM in its multiple-choice setting.
We raise this cap to 128 tokens to give the VLM sufficient space to return object identifiers for grounding.
For \textit{DirectMe-GT-PD}, which uses ground-truth depth, we upsample the $256 \times 192$ sensor depth to $504 \times 378$ using nearest-neighbor interpolation, with the intrinsics scaled accordingly.
To score the default configuration with estimated pose, we align it to the ground-truth trajectory by the Umeyama method~\cite{umeyama1991least} using the camera centers.
As in DirectMe's own evaluation protocol, we build its scene graph once over the whole video and limit retrieval to nodes first observed by the query time.
Node attributes and keyframes can therefore include later observations, giving DirectMe more information than the other methods receive.
The Umeyama alignment likewise uses the whole trajectory and serves only for scoring.

\subsection{MTU3D}
\label{sec:supp_mtu3d_details}

\mypara{Cached memory states.}
For efficient training and evaluation, we run MTU3D's perception stage once per scene and merge its per-frame detections into tracks with MTU3D's box-IoU matching and running-average update, storing a per-observation track log.
Unlike the original, we keep every detection with an objectness score above 0.1 and never prune tracks.
At each query timestamp, we reconstruct the memory from this log using only observations available up to that point:
every track with an observation at or before $\tau$ is included, with the box and features of its latest observation.
Due to memory constraints, we cap the number of tracks in memory at 512, keeping those with the highest detection score averaged over each track's observations up to $\tau$.

\mypara{Additional encoders.}
MTU3D embeds each object's box center and size into an object query.
We augment each object query with three lightweight encoders.
Each encoder applies a linear projection followed by layer normalization, and its output is added to the existing geometric embedding.
For scalar time values, we use 12-dimensional Fourier features consisting of sine and cosine functions with periods of 1, 4, 16, 64, 256, and 1{,}024 seconds.
The viewpoint encoder takes a 4-dimensional input: the 3D unit direction from the camera to the object's box center in memory, expressed in camera coordinates, and $\log(1+d)$, where $d$ is the distance in meters.
The recency encoder receives a 1-bit current-visibility indicator, together with the Fourier features of the time since the object's last observation.
The history encoder receives the Fourier features of the time since the object's first observation, together with $\log(1+n)$, where $n$ is the number of observations up to time $\tau$.
The three encoders project their 4D, 13D, and 13D inputs, respectively, into the 768-dimensional object-query space, adding 29{,}952 parameters in total.
The new encoders are zero-initialized, preserving the pretrained model's behavior at initialization.

\mypara{Training.}
We initialize from the released checkpoint and fine-tune all weights except the CLIP text backbone on the training split with AdamW (learning rate $10^{-4}$, weight decay $0.01$, $\beta = (0.9, 0.999)$), 500 warm-up steps, batch size 32, BF16 precision, and gradient clipping at norm 1, for 10 epochs.
We use MTU3D's grounding loss over candidate tracks plus its query-classification loss weighted by 0.1.
During training, we always retain the target tracks in memory.
We select the epoch with the best validation F1.
Each fine-tuned variant uses the same recipe with a different set of encoders enabled.

\subsection{Evaluation}
\label{sec:supp_metrics_evaluation}

For Qwen3D proposals and scene-graph nodes with box outputs, we match predictions to the ground-truth instance with the highest axis-aligned IoU, requiring an overlap of at least 0.25.
For predictions with only a 3D point (DirectMe scene graph nodes and DAAAM background nodes), we match to the smallest annotated box containing the point.
Predictions that cannot be matched count as false positives.
When multiple predictions map to the same instance, we count that instance once.
For MTU3D, we match updated track boxes to ground-truth instances at each observation using Hungarian assignment on axis-aligned IoU, retaining matches with IoU at least 0.25.
At query time, a predicted track is assigned to its most frequently matched instance over observations up to $\tau$, with ties resolved in favor of the most recent match.
A target is covered if any track kept in memory at $\tau$ matched it at an observation up to $\tau$.

For VLM pointing and scene-graph methods, Top-1 uses the first matched instance in the returned order.
For MTU3D and Qwen3D, we use the highest-scored candidate before applying the score threshold or top-k cutoff; if this candidate cannot be matched, Top-1 is counted as incorrect.

%% file: fig/families.tex
\begin{figure*}[t]
  \centering
  \includegraphics[width=\linewidth]{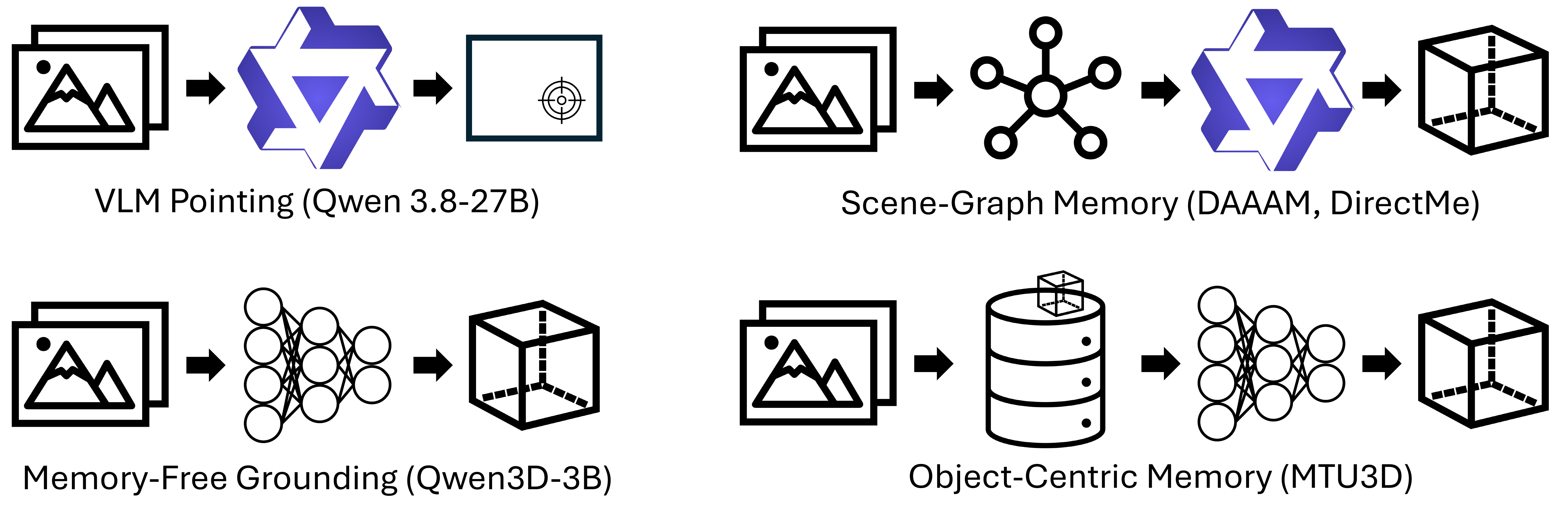}
  \vspace{-2em}
  \caption{
    \textbf{Baseline families.}
    We categorize the baselines into four families according to how they process and retain egocentric observations.
    \textbf{(1) VLM pointing} uses a VLM to select an observed frame and return a 2D point for each target.
    \textbf{(2) Memory-free grounding} processes input frames and predicts the grounding targets in an end-to-end manner.
    \textbf{(3) Scene-graph memory} incrementally organizes observations into an explicit scene graph that is used by a VLM to select the most relevant nodes for grounding.
    \textbf{(4) Object-centric memory} accumulates learned object representations in a persistent memory bank and uses it for grounding.
  }
  \vspace{-1em}
  \label{fig:families}
\end{figure*}

%% file: tab/supp_operators.tex
\begin{table*}[t]
    \centering
    \footnotesize
    \setlength{\tabcolsep}{2pt}
    \begin{tabular*}{\textwidth}{@{}lr@{\extracolsep{\fill}}rrrrrrrrrrrr@{}}
        \toprule
        \cellcolor{cvprblue!45}\fsysbf & & \multicolumn{2}{c}{\textbf{Memory-free}} & \multicolumn{4}{c}{\textbf{Scene-graph memory}} & \multicolumn{6}{c}{\textbf{Object-centric memory (MTU3D)}} \\
        \cmidrule(lr){3-4} \cmidrule(lr){5-8} \cmidrule(lr){9-14}
        \textbf{Operator} & \textbf{$n$} & \textbf{Qwen3.8\dag} & \textbf{Qwen3D} & \textbf{DAAAM} & \textbf{DM} & \textbf{+GT-P} & \textbf{+GT-PD} & \textbf{ZS} & \textbf{FT} & \textbf{+hist} & \textbf{+rec} & \textbf{+view} & \textbf{EgoR} \\
        \midrule
        \rowcolor{black!7}\multicolumn{14}{l}{\emph{Temporal}} \\
        \texttt{FirstSeen} & 1{,}005 & \textbf{14.8} & 9.4 & 8.9 & 0.6 & 7.0 & 10.0 & 1.5 & 10.9 & 12.8 & 11.8 & 12.3 & 13.6 \\
        \texttt{NthSeen} & 1{,}744 & 10.8 & 7.5 & 6.5 & 0.4 & 5.4 & 6.3 & 1.0 & 7.8 & 9.3 & 8.6 & 10.1 & \textbf{12.0} \\
        \texttt{LastSeen} & 1{,}134 & \textbf{12.6} & 8.6 & 6.1 & 0.6 & 5.2 & 6.7 & 1.0 & 8.6 & 9.3 & 9.5 & 9.6 & 11.2 \\
        \texttt{MostRecentlySeen} & 1{,}665 & 10.4 & 9.3 & 7.2 & 0.4 & 5.7 & 8.0 & 2.1 & 9.7 & 10.3 & 11.6 & 11.7 & \textbf{13.2} \\
        \rowcolor{black!7}\multicolumn{14}{l}{\emph{Visibility}} \\
        \texttt{CurrentlyVisible} & 2{,}031 & 16.3 & 10.7 & 9.0 & 0.7 & 8.8 & 10.7 & 1.9 & 12.6 & 14.0 & 16.1 & 16.1 & \textbf{18.5} \\
        \rowcolor{black!7}\multicolumn{14}{l}{\emph{Egocentric distance}} \\
        \texttt{NearestToCamera} & 1{,}465 & 12.6 & 9.9 & 9.7 & 0.4 & 7.5 & 10.0 & 1.7 & 10.3 & 11.4 & 11.7 & 14.3 & \textbf{15.3} \\
        \texttt{FarthestFromCamera} & 1{,}447 & 9.7 & 9.8 & 7.1 & 0.3 & 6.4 & 9.2 & 1.1 & 9.8 & 11.6 & 9.6 & 12.6 & \textbf{14.7} \\
        \rowcolor{black!7}\multicolumn{14}{l}{\emph{Egocentric depth}} \\
        \texttt{CloserThan} & 739 & 11.4 & 11.7 & 10.5 & 0.7 & 8.4 & 9.5 & 1.0 & 13.6 & 15.2 & 17.1 & 20.3 & \textbf{22.2} \\
        \texttt{FartherThan} & 605 & 12.5 & 12.8 & 11.2 & 0.2 & 7.3 & 7.6 & 1.8 & 12.2 & 15.6 & 14.4 & 19.0 & \textbf{21.1} \\
        \texttt{Between} & 289 & \textbf{10.0} & 9.0 & 6.5 & 0.4 & 8.0 & 9.9 & 1.6 & 7.9 & 8.5 & 9.8 & 9.7 & 9.4 \\
        \texttt{Behind} & 256 & 7.6 & 8.5 & 5.7 & 0.0 & 2.8 & 6.0 & 1.6 & 6.9 & 7.6 & 7.6 & 7.8 & \textbf{11.4} \\
        \rowcolor{black!7}\multicolumn{14}{l}{\emph{Lateral}} \\
        \texttt{LeftOf} & 639 & 8.0 & \textbf{8.7} & 5.4 & 0.7 & 3.6 & 5.1 & 0.9 & 7.2 & 6.4 & 7.9 & 6.5 & 8.3 \\
        \texttt{RightOf} & 725 & 7.7 & 9.3 & 5.3 & 0.3 & 6.6 & 9.1 & 1.2 & 8.3 & 10.3 & 9.0 & 9.6 & \textbf{11.2} \\
        \rowcolor{black!7}\multicolumn{14}{l}{\emph{Identity}} \\
        \texttt{The} & 1{,}544 & 17.2 & 11.5 & 10.3 & 0.4 & 8.7 & 10.8 & 3.3 & 14.8 & 16.2 & 15.7 & 16.7 & \textbf{17.8} \\
        \rowcolor{black!7}\multicolumn{14}{l}{\emph{Proximity}} \\
        \texttt{NextTo} & 752 & 13.4 & 12.4 & 9.0 & 0.9 & 6.2 & 10.7 & 1.5 & 10.6 & 10.7 & 11.5 & 13.4 & \textbf{14.1} \\
        \rowcolor{black!7}\multicolumn{14}{l}{\emph{Relational superlative}} \\
        \texttt{Nearest} & 896 & \textbf{9.9} & 8.1 & 6.5 & 0.6 & 4.8 & 6.7 & 1.5 & 6.8 & 7.2 & 7.2 & 7.8 & 8.7 \\
        \texttt{Farthest} & 972 & \textbf{8.4} & 7.3 & 5.9 & 0.4 & 4.3 & 3.3 & 1.0 & 5.5 & 6.5 & 6.2 & 5.8 & 7.4 \\
        \rowcolor{black!7}\multicolumn{14}{l}{\emph{Set}} \\
        \texttt{Union} & 2{,}260 & \textbf{19.2} & 10.3 & 9.6 & 0.5 & 8.4 & 11.2 & 1.6 & 14.7 & 16.1 & 15.7 & 16.8 & 18.9 \\
        \texttt{Difference} & 76 & 5.5 & 3.2 & 0.3 & 0.0 & \textbf{8.3} & 4.8 & 0.0 & 4.0 & 1.8 & 6.8 & 5.3 & 8.2 \\
        \midrule
        \rowcolor{black!7}\multicolumn{14}{l}{\emph{Ordinal position $N$ in \texttt{NthSeen}}} \\
        $N=2$ & 789 & 11.6 & 8.2 & 6.8 & 0.2 & 6.5 & 7.0 & 1.1 & 9.0 & 10.3 & 9.7 & 10.3 & \textbf{12.5} \\
        $N=3$ & 466 & 12.2 & 8.4 & 7.7 & 0.7 & 5.6 & 6.6 & 1.3 & 10.0 & 11.3 & 10.1 & 11.8 & \textbf{14.4} \\
        $N=4$ & 298 & 8.9 & 6.0 & 4.7 & 0.9 & 3.7 & 5.9 & 0.5 & 4.1 & 6.4 & 6.2 & \textbf{9.4} & 8.8 \\
        $N=5$ & 191 & 6.9 & 4.9 & 4.9 & 0.0 & 3.0 & 3.1 & 0.7 & 3.7 & 4.5 & 4.2 & 6.1 & \textbf{9.0} \\
        \bottomrule
    \end{tabular*}
    \vspace{-0.75em}
    \caption{
        \textbf{Per-operator performance.}
        \fsys for queries whose program contains each operator; rows can overlap.
        Operators with fewer than 50 queries are omitted (\texttt{Above} $n{=}17$, \texttt{Below} $n{=}14$, \texttt{Intersection} $n{=}11$).
        The final block breaks \texttt{NthSeen} down by ordinal position.
        EgoR-MTU3D is strongest on camera-depth comparisons, while ordinal references become harder beyond the third instance.
        DM denotes DirectMe; ZS/FT denote MTU3D zero-shot/fine-tuned; +hist/+rec/+view add the respective encoder; EgoR denotes EgoR-MTU3D.}
    \label{tab:supp_operators}
    \vspace{-1em}
\end{table*}

%% file: sec/X2-analysis.tex
\section{Additional Analysis}
\label{sec:supp_analysis}

We provide additional analysis of the benchmarking results, breaking down performance along additional axes and providing insights into the behavior of different methods.
Unless otherwise stated, results in this section use the same 10,000-query test subset as the main results in \cref{tab:results}.
Per-target properties (size, observation duration) refer to the first ground-truth target of a query.
\dag~marks the VLM's semi-oracle readout.

\subsection{Fine-Grained Analysis by Operator}
\label{sec:supp_analysis_operators}

We provide a per-operator breakdown of grounding performance in \cref{tab:supp_operators}.
With this fine-grained view, we can clearly see how different methods perform on specific types of queries, and how the addition of different encoders to MTU3D affects its performance on each operator.

EgoR-MTU3D is the best method on 11 of the 19 operators, and the VLM is the best on six of the remaining eight.
The two camera-depth comparisons are EgoR-MTU3D's best operators (\texttt{CloserThan} 22.2, \texttt{FartherThan} 21.1), which see significant improvement from the viewpoint encoder.
However, \texttt{Between} and \texttt{Behind} do not see the same benefit from the viewpoint encoder and remain difficult, likely because they additionally require the target to lie within a $15^\circ$ cone around the camera-to-anchor direction, rather than just depth ordering.
Superlatives relative to other objects (\texttt{Nearest}, \texttt{Farthest}) are among the weakest operators for the MTU3D variants, likely because they require comparing distances between remembered objects.

Among the temporal operators, \texttt{FirstSeen} is consistently easier than \texttt{LastSeen}.
We hypothesize that this is because locating the most recently discovered instance requires remembering and reasoning about all seen instances of a category, while locating the first-seen instance can be done by simply remembering the first instance and ignoring subsequent ones.
Performance on \texttt{NthSeen} declines at higher ordinal positions: EgoR-MTU3D falls from 12.5--14.4 at $N=2$--3 to 8.8--9.0 at $N=4$--5, while the VLM falls from 11.6--12.2 to 8.9 and 6.9, respectively.

This fine-grained analysis of per-operator performance provides valuable insights into the strengths and weaknesses of different methods and is possible because of the compositional nature of our query generation process.

\subsection{Depth-2 Queries Are Not Harder}
\label{sec:supp_analysis_composition}
\input{tab/supp_composition}

In contrast to our expectation that composing operators would make queries harder, we find that depth-2 queries are not harder than depth-1 queries for nine of the twelve evaluated methods, as shown for the main methods in \cref{tab:supp_composition}; the exceptions are DirectMe-GT-P, DirectMe-GT-PD, and zero-shot MTU3D.
We hypothesize that this is because nearly half of the depth-1 queries are pure temporal orderings, which are among the hardest query types.
When these temporal queries are excluded, performance on depth-1 queries rises for every method, and depth-1 performance matches or exceeds depth-2 for all methods except the VLM and Qwen3D, for which the gap narrows.
In depth-2 queries, the inner referent may also act as a constraint to reduce the set of candidate targets, making it easier to select the correct target.

\subsection{Same-Category Distractors Are Hard to Disambiguate}
\label{sec:supp_analysis_ambiguity}
\input{tab/supp_ambiguity}

The number of observed objects of the target's category is one of the strongest predictors of difficulty, as shown in \cref{tab:supp_ambiguity}.
When the target is the only observed instance of its category, VLM pointing reaches 23.7 \fsys{} and EgoR-MTU3D reaches 22.2; their performance drops to 5.0 and 8.2, respectively, when there are ten or more observed instances.
\fcom{} shows a similar trend, indicating that selection errors contribute to the decline even when targets are available.
Having multiple same-category candidates is a common scenario, so improving the ability to disambiguate between them is crucial for enhancing overall grounding performance.

\subsection{Observation Duration Predicts Difficulty}
\label{sec:supp_analysis_duration}
\input{tab/supp_observation}

A target's observation duration is another strong predictor of difficulty, as shown in \cref{tab:supp_observation}.
All methods perform poorly on targets seen for at most one second (\fsys{} at most 6.2), whereas EgoR-MTU3D achieves 19.6 on queries whose targets were observed for over 30\,s.
For memory-based methods, limited coverage is a major contributor.
Only a third of queries with briefly seen targets are covered (34.9\% for MTU3D, 34.5\% for DAAAM, 32.0\% for DirectMe-GT-PD), compared to 83--96\% of queries whose targets are observed for over 30\,s.
For non-memory methods, even when they see the briefly observed targets (92.7\% for the VLM), they still score poorly (6.2 \fsys), indicating that selecting such targets is difficult.

\subsection{Small Targets Are Hard to Ground}
\label{sec:supp_analysis_size}
\input{tab/supp_size}

Small objects are another source of difficulty, as they are often missed by perception and therefore never enter memory, as shown in \cref{tab:supp_size}.
For queries whose first ground-truth target has a longest box axis of at most 25\,cm, coverage is 32.7\% for MTU3D and 51.7\% for DirectMe-GT-PD, compared with approximately 80\% for targets between 0.5 and 2\,m.
No method grounds small objects well, with \fsys{} below 6 in the smallest size bin for all methods.
Together with \cref{sec:supp_analysis_duration}, these results suggest that memory-based methods have low coverage because they often fail to perceive small or briefly observed objects.
This reflects the partial and noisy observations of egocentric video and highlights the need for more robust perception and memory modules.

\subsection{Unreliable Frame Selection by the VLM}
\label{sec:supp_analysis_vlm_frames}

The VLM is free to point at any frame in which it sees the target best, and it uses this freedom: even when all targets are visible in the current frame, it chooses the current frame in only 16.6\% of its answers, and the chosen frame is on average 54\,s old.
However, the chosen frame often shows no target at all: for queries with currently visible targets, 38\% of the chosen frames show none of the query's targets, rising to 51\% for queries with remembered targets.
This indicates that the VLM cannot reliably locate the frame the reference is about, which bottlenecks its performance.

\subsection{Sensitivity to Evaluation Subset Size}
\label{sec:supp_analysis_subset}
\input{tab/supp_subset}

\Cref{tab:supp_subset} shows the evaluation results on nested subsets of 2,000 to 10,000 queries.
The performance of all methods is stable across these subsets, with no method's \fsys{} changing by more than one point.
This suggests that our stratified sampling is effective in keeping each subset approximately representative of the overall distribution of test queries.

%% file: tab/supp_composition.tex
\begin{table}[t]
    \centering
    \footnotesize
    \setlength{\tabcolsep}{1.8pt}
    \begin{tabular*}{\columnwidth}{@{}l@{\extracolsep{\fill}}ccc@{}}
        \toprule
        \cellcolor{cvprblue!45}\fsysbf
          & \multicolumn{2}{c}{\textbf{Program depth}}
          & \multicolumn{1}{c}{\textbf{Depth-1 subset}} \\
        \cmidrule(lr){2-3} \cmidrule(l){4-4}
        \textbf{Method}
          & \shortstack{\textbf{1}\\\scriptsize$n{=}1{,}749$}
          & \shortstack{\textbf{2}\\\scriptsize$n{=}8{,}251$}
          & \shortstack{\textbf{Non-temporal}\\\scriptsize$n{=}950$} \\
        \midrule
        Qwen3.8\dag~\cite{qwen38}
          & \cellcolor{cvprblue!7}10.4 & \cellcolor{cvprblue!45}12.4 & \cellcolor{cvprblue!25}11.5 \\
        Qwen3D~\cite{lin2026qwen3d}
          & \cellcolor{cvprblue!7}8.6 & \cellcolor{cvprblue!45}9.8 & \cellcolor{cvprblue!25}9.7 \\
        DAAAM~\cite{gorlo2026describe}
          & \cellcolor{cvprblue!7}7.5 & \cellcolor{cvprblue!25}7.9 & \cellcolor{cvprblue!45}9.2 \\
        DirectMe~\cite{wang2026keep}
          & \cellcolor{cvprblue!7}0.3 & \cellcolor{cvprblue!45}0.5 & \cellcolor{cvprblue!45}0.5 \\
        DirectMe-GT-PD
          & \cellcolor{cvprblue!25}10.2 & \cellcolor{cvprblue!7}8.4 & \cellcolor{cvprblue!45}11.9 \\
        MTU3D~\cite{zhu2025move} FT
          & \cellcolor{cvprblue!7}8.8 & \cellcolor{cvprblue!25}10.3 & \cellcolor{cvprblue!45}10.6 \\
        EgoR-MTU3D
          & \cellcolor{cvprblue!7}13.7 & \cellcolor{cvprblue!25}14.2 & \cellcolor{cvprblue!45}16.2 \\
        \bottomrule
    \end{tabular*}
    \vspace{-0.75em}
    \caption{
      \textbf{Depth-2 queries are not harder.}
      \fsys{} by program depth.
      Nearly half of the depth-1 queries (46\%) are pure temporal orderings, a hard family; without them (right column), depth-1 scores rise for every method and match or exceed depth 2 for all but the VLM and Qwen3D.
      Darker cells indicate better performance within each row.
    }
    \label{tab:supp_composition}
    \vspace{-1em}
\end{table}

%% file: tab/supp_ambiguity.tex
\begin{table}[t]
    \centering
    \footnotesize
    \setlength{\tabcolsep}{1.8pt}
    \begin{tabular*}{\columnwidth}{@{}l@{\extracolsep{\fill}}ccccc@{}}
        \toprule
        \cellcolor{cvprblue!45}\fsysbf & \multicolumn{5}{c}{\textbf{Observed instances of target category}} \\
        \cmidrule(lr){2-6}
        \textbf{Method}
          & \shortstack{1\\\tiny$n{=}737$}
          & \shortstack{2\\\tiny$n{=}2{,}748$}
          & \shortstack{3--4\\\tiny$n{=}2{,}850$}
          & \shortstack{5--9\\\tiny$n{=}2{,}523$}
          & \shortstack{$\geq$10\\\tiny$n{=}1{,}142$} \\
        \midrule
        Qwen3.8\dag~\cite{qwen38}
          & \cellcolor{cvprblue!45}23.7 & \cellcolor{cvprblue!35}15.3 & \cellcolor{cvprblue!25}11.5 & \cellcolor{cvprblue!15}8.9 & \cellcolor{cvprblue!7}5.0 \\
        Qwen3D~\cite{lin2026qwen3d}
          & \cellcolor{cvprblue!45}12.3 & \cellcolor{cvprblue!35}10.4 & \cellcolor{cvprblue!25}10.2 & \cellcolor{cvprblue!15}9.2 & \cellcolor{cvprblue!7}5.2 \\
        DAAAM~\cite{gorlo2026describe}
          & \cellcolor{cvprblue!45}12.0 & \cellcolor{cvprblue!35}9.2 & \cellcolor{cvprblue!25}8.3 & \cellcolor{cvprblue!15}6.3 & \cellcolor{cvprblue!7}4.4 \\
        DirectMe~\cite{wang2026keep}
          & \cellcolor{cvprblue!35}0.5 & \cellcolor{cvprblue!25}0.3 & \cellcolor{cvprblue!45}0.8 & \cellcolor{cvprblue!7}0.2 & \cellcolor{cvprblue!25}0.3 \\
        DirectMe-GT-PD
          & \cellcolor{cvprblue!45}14.2 & \cellcolor{cvprblue!35}9.6 & \cellcolor{cvprblue!25}8.7 & \cellcolor{cvprblue!15}7.5 & \cellcolor{cvprblue!7}5.5 \\
        MTU3D~\cite{zhu2025move} FT
          & \cellcolor{cvprblue!45}19.5 & \cellcolor{cvprblue!35}11.2 & \cellcolor{cvprblue!25}10.6 & \cellcolor{cvprblue!15}8.4 & \cellcolor{cvprblue!7}3.6 \\
        EgoR-MTU3D
          & \cellcolor{cvprblue!45}22.2 & \cellcolor{cvprblue!25}14.5 & \cellcolor{cvprblue!35}15.0 & \cellcolor{cvprblue!15}13.1 & \cellcolor{cvprblue!7}8.2 \\
        \midrule
        \cellcolor{Orange!45}\fcombf & \multicolumn{5}{c}{\textbf{Observed instances of target category}} \\
        \cmidrule(lr){2-6}
        \textbf{Method}
          & \shortstack{1\\\tiny$n{=}737$}
          & \shortstack{2\\\tiny$n{=}2{,}748$}
          & \shortstack{3--4\\\tiny$n{=}2{,}850$}
          & \shortstack{5--9\\\tiny$n{=}2{,}523$}
          & \shortstack{$\geq$10\\\tiny$n{=}1{,}142$} \\
        \midrule
        Qwen3.8\dag~\cite{qwen38}
          & \cellcolor{Orange!45}23.9 & \cellcolor{Orange!35}15.5 & \cellcolor{Orange!25}11.6 & \cellcolor{Orange!15}9.0 & \cellcolor{Orange!7}5.1 \\
        Qwen3D~\cite{lin2026qwen3d}
          & \cellcolor{Orange!45}13.2 & \cellcolor{Orange!35}11.1 & \cellcolor{Orange!25}10.6 & \cellcolor{Orange!15}9.5 & \cellcolor{Orange!7}5.4 \\
        DAAAM~\cite{gorlo2026describe}
          & \cellcolor{Orange!45}15.3 & \cellcolor{Orange!35}12.3 & \cellcolor{Orange!25}11.0 & \cellcolor{Orange!15}8.2 & \cellcolor{Orange!7}6.1 \\
        DirectMe~\cite{wang2026keep}
          & \cellcolor{Orange!35}1.7 & \cellcolor{Orange!25}1.3 & \cellcolor{Orange!45}2.9 & \cellcolor{Orange!7}0.9 & \cellcolor{Orange!15}1.1 \\
        DirectMe-GT-PD
          & \cellcolor{Orange!45}19.7 & \cellcolor{Orange!35}14.1 & \cellcolor{Orange!25}12.6 & \cellcolor{Orange!15}10.6 & \cellcolor{Orange!7}8.7 \\
        MTU3D~\cite{zhu2025move} FT
          & \cellcolor{Orange!45}28.9 & \cellcolor{Orange!35}17.8 & \cellcolor{Orange!25}16.4 & \cellcolor{Orange!15}13.0 & \cellcolor{Orange!7}6.5 \\
        EgoR-MTU3D
          & \cellcolor{Orange!45}32.7 & \cellcolor{Orange!35}23.0 & \cellcolor{Orange!35}23.0 & \cellcolor{Orange!15}20.1 & \cellcolor{Orange!7}14.6 \\
        \bottomrule
    \end{tabular*}
    \vspace{-0.75em}
    \caption{
      \textbf{Target ambiguity hurts performance.}
      As the number of observed instances of the target category increases, performance drops for all methods.
      Darker cells indicate better performance within each row.
    }
    \label{tab:supp_ambiguity}
    \vspace{-1em}
\end{table}

%% file: tab/supp_observation.tex
\begin{table}[t]
    \centering
    \footnotesize
    \setlength{\tabcolsep}{1.8pt}
    \begin{tabular*}{\columnwidth}{@{}l@{\extracolsep{\fill}}ccccc@{}}
        \toprule
        \cellcolor{cvprblue!45}\fsysbf & \multicolumn{5}{c}{\textbf{Target visibility before $\tau$ (s)}} \\
        \cmidrule(lr){2-6}
        \textbf{Method}
          & \shortstack{$\leq$1\\\tiny$n{=}438$}
          & \shortstack{1--3\\\tiny$n{=}957$}
          & \shortstack{3--10\\\tiny$n{=}2{,}817$}
          & \shortstack{10--30\\\tiny$n{=}4{,}024$}
          & \shortstack{$>$30\\\tiny$n{=}1{,}764$} \\
        \midrule
        Qwen3.8\dag~\cite{qwen38}
          & \cellcolor{cvprblue!7}6.2 & \cellcolor{cvprblue!15}10.0 & \cellcolor{cvprblue!25}11.1 & \cellcolor{cvprblue!35}13.2 & \cellcolor{cvprblue!45}13.8 \\
        Qwen3D~\cite{lin2026qwen3d}
          & \cellcolor{cvprblue!7}2.7 & \cellcolor{cvprblue!15}5.7 & \cellcolor{cvprblue!25}8.0 & \cellcolor{cvprblue!35}10.9 & \cellcolor{cvprblue!45}13.0 \\
        DAAAM~\cite{gorlo2026describe}
          & \cellcolor{cvprblue!7}0.9 & \cellcolor{cvprblue!15}2.0 & \cellcolor{cvprblue!25}5.4 & \cellcolor{cvprblue!35}10.2 & \cellcolor{cvprblue!45}11.4 \\
        DirectMe~\cite{wang2026keep}
          & \cellcolor{cvprblue!25}0.5 & \cellcolor{cvprblue!45}0.6 & \cellcolor{cvprblue!7}0.2 & \cellcolor{cvprblue!25}0.5 & \cellcolor{cvprblue!45}0.6 \\
        DirectMe-GT-PD
          & \cellcolor{cvprblue!7}4.5 & \cellcolor{cvprblue!15}5.8 & \cellcolor{cvprblue!25}7.9 & \cellcolor{cvprblue!35}9.5 & \cellcolor{cvprblue!45}10.5 \\
        MTU3D~\cite{zhu2025move} FT
          & \cellcolor{cvprblue!7}4.5 & \cellcolor{cvprblue!15}6.9 & \cellcolor{cvprblue!25}8.1 & \cellcolor{cvprblue!35}11.0 & \cellcolor{cvprblue!45}14.1 \\
        EgoR-MTU3D
          & \cellcolor{cvprblue!7}4.7 & \cellcolor{cvprblue!15}7.7 & \cellcolor{cvprblue!25}11.8 & \cellcolor{cvprblue!35}15.9 & \cellcolor{cvprblue!45}19.6 \\
        \midrule
        \cellcolor{ForestGreen!45}\textbf{Cov\%} & \multicolumn{5}{c}{\textbf{Target visibility before $\tau$ (s)}} \\
        \cmidrule(lr){2-6}
        \textbf{Method}
          & \shortstack{$\leq$1\\\tiny$n{=}438$}
          & \shortstack{1--3\\\tiny$n{=}957$}
          & \shortstack{3--10\\\tiny$n{=}2{,}817$}
          & \shortstack{10--30\\\tiny$n{=}4{,}024$}
          & \shortstack{$>$30\\\tiny$n{=}1{,}764$} \\
        \midrule
        Qwen3.8\dag~\cite{qwen38}
          & \cellcolor{ForestGreen!7}92.7 & \cellcolor{ForestGreen!15}96.6 & \cellcolor{ForestGreen!25}99.4 & \cellcolor{ForestGreen!35}99.9 & \cellcolor{ForestGreen!45}100.0 \\
        Qwen3D~\cite{lin2026qwen3d}
          & \cellcolor{ForestGreen!7}70.3 & \cellcolor{ForestGreen!15}84.8 & \cellcolor{ForestGreen!25}95.5 & \cellcolor{ForestGreen!35}99.8 & \cellcolor{ForestGreen!45}100.0 \\
        DAAAM~\cite{gorlo2026describe}
          & \cellcolor{ForestGreen!7}34.5 & \cellcolor{ForestGreen!15}51.8 & \cellcolor{ForestGreen!25}68.5 & \cellcolor{ForestGreen!35}87.1 & \cellcolor{ForestGreen!45}95.7 \\
        DirectMe~\cite{wang2026keep}
          & \cellcolor{ForestGreen!7}10.0 & \cellcolor{ForestGreen!15}12.5 & \cellcolor{ForestGreen!25}17.5 & \cellcolor{ForestGreen!35}34.2 & \cellcolor{ForestGreen!45}62.6 \\
        DirectMe-GT-PD
          & \cellcolor{ForestGreen!7}32.0 & \cellcolor{ForestGreen!15}48.0 & \cellcolor{ForestGreen!25}64.3 & \cellcolor{ForestGreen!35}81.2 & \cellcolor{ForestGreen!45}92.1 \\
        MTU3D~\cite{zhu2025move} FT
          & \cellcolor{ForestGreen!7}34.9 & \cellcolor{ForestGreen!15}49.6 & \cellcolor{ForestGreen!25}60.2 & \cellcolor{ForestGreen!35}75.5 & \cellcolor{ForestGreen!45}83.2 \\
        EgoR-MTU3D
          & \cellcolor{ForestGreen!7}34.9 & \cellcolor{ForestGreen!15}49.6 & \cellcolor{ForestGreen!25}60.2 & \cellcolor{ForestGreen!35}75.5 & \cellcolor{ForestGreen!45}83.2 \\
        \bottomrule
    \end{tabular*}
    \vspace{-0.75em}
    \caption{
      \textbf{Briefly seen targets are difficult to ground.}
      As targets are observed for longer periods of time, they enter memory more reliably and are grounded more accurately.
      Darker cells indicate better performance within each row.
    }
    \label{tab:supp_observation}
    \vspace{-1em}
\end{table}

%% file: tab/supp_size.tex
\begin{table}[t]
    \centering
    \footnotesize
    \setlength{\tabcolsep}{1.8pt}
    \begin{tabular*}{\columnwidth}{@{}l@{\extracolsep{\fill}}ccccc@{}}
        \toprule
        \cellcolor{cvprblue!45}\fsysbf & \multicolumn{5}{c}{\textbf{Target size (longest box axis, m)}} \\
        \cmidrule(lr){2-6}
        \textbf{Method}
          & \shortstack{$\leq$0.25\\\tiny$n{=}1{,}714$}
          & \shortstack{0.25--0.5\\\tiny$n{=}2{,}268$}
          & \shortstack{0.5--1\\\tiny$n{=}2{,}750$}
          & \shortstack{1--2\\\tiny$n{=}1{,}919$}
          & \shortstack{$>$2\\\tiny$n{=}1{,}349$} \\
        \midrule
        Qwen3.8\dag~\cite{qwen38}
          & \cellcolor{cvprblue!7}5.6 & \cellcolor{cvprblue!15}9.3 & \cellcolor{cvprblue!35}14.2 & \cellcolor{cvprblue!25}13.5 & \cellcolor{cvprblue!45}18.8 \\
        Qwen3D~\cite{lin2026qwen3d}
          & \cellcolor{cvprblue!7}2.0 & \cellcolor{cvprblue!15}7.8 & \cellcolor{cvprblue!35}12.9 & \cellcolor{cvprblue!45}13.1 & \cellcolor{cvprblue!25}10.7 \\
        DAAAM~\cite{gorlo2026describe}
          & \cellcolor{cvprblue!7}4.6 & \cellcolor{cvprblue!15}7.7 & \cellcolor{cvprblue!35}8.7 & \cellcolor{cvprblue!25}8.6 & \cellcolor{cvprblue!45}9.5 \\
        DirectMe~\cite{wang2026keep}
          & \cellcolor{cvprblue!7}0.0 & \cellcolor{cvprblue!15}0.3 & \cellcolor{cvprblue!25}0.4 & \cellcolor{cvprblue!45}0.9 & \cellcolor{cvprblue!45}0.9 \\
        DirectMe-GT-PD
          & \cellcolor{cvprblue!15}5.9 & \cellcolor{cvprblue!25}9.0 & \cellcolor{cvprblue!45}11.4 & \cellcolor{cvprblue!35}9.6 & \cellcolor{cvprblue!7}5.1 \\
        MTU3D~\cite{zhu2025move} FT
          & \cellcolor{cvprblue!7}3.3 & \cellcolor{cvprblue!15}6.8 & \cellcolor{cvprblue!25}11.2 & \cellcolor{cvprblue!35}13.6 & \cellcolor{cvprblue!45}16.8 \\
        EgoR-MTU3D
          & \cellcolor{cvprblue!7}3.9 & \cellcolor{cvprblue!15}10.4 & \cellcolor{cvprblue!25}16.7 & \cellcolor{cvprblue!45}19.9 & \cellcolor{cvprblue!35}19.8 \\
        \midrule
        \cellcolor{ForestGreen!45}\textbf{Cov\%} & \multicolumn{5}{c}{\textbf{Target size (longest box axis, m)}} \\
        \cmidrule(lr){2-6}
        \textbf{Method}
          & \shortstack{$\leq$0.25\\\tiny$n{=}1{,}714$}
          & \shortstack{0.25--0.5\\\tiny$n{=}2{,}268$}
          & \shortstack{0.5--1\\\tiny$n{=}2{,}750$}
          & \shortstack{1--2\\\tiny$n{=}1{,}919$}
          & \shortstack{$>$2\\\tiny$n{=}1{,}349$} \\
        \midrule
        Qwen3.8\dag~\cite{qwen38}
          & \cellcolor{ForestGreen!7}98.1 & \cellcolor{ForestGreen!15}99.0 & \cellcolor{ForestGreen!35}99.4 & \cellcolor{ForestGreen!35}99.4 & \cellcolor{ForestGreen!45}99.6 \\
        Qwen3D~\cite{lin2026qwen3d}
          & \cellcolor{ForestGreen!7}93.9 & \cellcolor{ForestGreen!15}95.9 & \cellcolor{ForestGreen!25}96.1 & \cellcolor{ForestGreen!45}96.8 & \cellcolor{ForestGreen!45}96.8 \\
        DAAAM~\cite{gorlo2026describe}
          & \cellcolor{ForestGreen!7}58.0 & \cellcolor{ForestGreen!15}76.5 & \cellcolor{ForestGreen!25}82.9 & \cellcolor{ForestGreen!35}83.8 & \cellcolor{ForestGreen!45}85.3 \\
        DirectMe~\cite{wang2026keep}
          & \cellcolor{ForestGreen!7}8.6 & \cellcolor{ForestGreen!15}16.0 & \cellcolor{ForestGreen!25}35.6 & \cellcolor{ForestGreen!45}51.4 & \cellcolor{ForestGreen!35}49.0 \\
        DirectMe-GT-PD
          & \cellcolor{ForestGreen!7}51.7 & \cellcolor{ForestGreen!15}70.7 & \cellcolor{ForestGreen!45}80.3 & \cellcolor{ForestGreen!45}80.3 & \cellcolor{ForestGreen!25}78.9 \\
        MTU3D~\cite{zhu2025move} FT
          & \cellcolor{ForestGreen!7}32.7 & \cellcolor{ForestGreen!15}67.7 & \cellcolor{ForestGreen!45}82.4 & \cellcolor{ForestGreen!35}79.0 & \cellcolor{ForestGreen!25}70.6 \\
        EgoR-MTU3D
          & \cellcolor{ForestGreen!7}32.7 & \cellcolor{ForestGreen!15}67.7 & \cellcolor{ForestGreen!45}82.4 & \cellcolor{ForestGreen!35}79.0 & \cellcolor{ForestGreen!25}70.6 \\
        \bottomrule
    \end{tabular*}
    \vspace{-0.75em}
    \caption{
      \textbf{Methods struggle with small objects.}
      Smaller objects are often missed by perception and therefore never enter memory, leading to low coverage and poor grounding performance.
      Darker cells indicate better performance within each row.
      }
    \label{tab:supp_size}
    \vspace{-1em}
\end{table}

%% file: tab/supp_subset.tex
\begin{table}[t]
    \centering
    \footnotesize
    \setlength{\tabcolsep}{1.8pt}
    \begin{tabular*}{\linewidth}{@{}l@{\extracolsep{\fill}}rrrrr@{}}
        \toprule
        \cellcolor{cvprblue!45}\fsysbf & \multicolumn{5}{c}{\textbf{Number of evaluation queries}} \\
        \cmidrule(lr){2-6}
        \textbf{Method} & \textbf{2{,}000} & \textbf{4{,}000} & \textbf{6{,}000} & \textbf{8{,}000} & \textbf{10{,}000} \\
        \midrule
        \multicolumn{6}{l}{\emph{1.\ VLM Pointing}} \\
        Qwen3.8\dag~\cite{qwen38}                 & 12.4 & 12.5 & 12.6 & 12.3 & 12.1 \\
        \midrule
        \multicolumn{6}{l}{\emph{2.\ Memory-Free Grounding}} \\
        Qwen3D~\cite{lin2026qwen3d}             & 9.9 & 10.0 & 9.5 & 9.7 & 9.6 \\
        \midrule
        \multicolumn{6}{l}{\emph{3.\ Structured Scene-Graph Memory}} \\
        DAAAM~\cite{gorlo2026describe}          & 7.5 & 7.9 & 7.6 & 7.8 & 7.9 \\
        DirectMe~\cite{wang2026keep}            & 0.6 & 0.5 & 0.5 & 0.5 & 0.5 \\
        DirectMe-GT-P                            & 7.6 & 7.0 & 6.6 & 6.7 & 6.7 \\
        DirectMe-GT-PD                           & 9.4 & 9.0 & 8.8 & 8.7 & 8.7 \\
        \midrule
        \multicolumn{6}{l}{\emph{4.\ Object-Centric Memory}} \\
        MTU3D~\cite{zhu2025move} zero-shot       & 1.6 & 1.7 & 1.7 & 1.8 & 1.8 \\
        MTU3D fine-tuned                         & 10.1 & 10.4 & 10.0 & 9.9 & 10.1 \\
        \quad w/ history enc.                    & 11.8 & 11.4 & 11.1 & 11.1 & 11.3 \\
        \quad w/ recency enc.                    & 11.7 & 11.8 & 11.4 & 11.5 & 11.5 \\
        \quad w/ viewpoint enc.                  & 12.9 & 13.2 & 12.7 & 12.6 & 12.6 \\
        EgoR-MTU3D                               & 14.1 & 14.3 & 14.2 & 14.1 & 14.1 \\
        \bottomrule
    \end{tabular*}
    \vspace{-0.75em}
    \caption{
        \textbf{Results are stable across evaluation subsets.}
        We evaluate all methods on nested subsets of 2,000 to 10,000 queries, and report \fsys{} for each subset.
        The performance of all methods is stable across these subsets, with no method's \fsys{} changing by more than one point.
    }
    \label{tab:supp_subset}
    \vspace{-1em}
\end{table}

%% file: sec/X3-prompts.tex
\section{VLM Prompts}
\label{sec:supp_prompts}

\newenvironment{promptbox}
  {\par\medskip\begingroup\footnotesize\ttfamily\raggedright\frenchspacing\setlength{\parindent}{0pt}\setlength{\parskip}{0.45em}\noindent}
  {\par\endgroup\medskip}

We provide the prompts we used for Qwen 3.8-27B (\cref{sec:supp_qwen_prompts}), DAAAM (\cref{sec:supp_daaam_prompts}), and DirectMe (\cref{sec:supp_directme_prompts}) in our benchmarking experiments.
Placeholders in curly braces are filled per query, and the referring expression is inserted exactly as generated.
Prompts inherited unchanged from the baselines are omitted:
DAAAM's system prompt and tool descriptions, DirectMe's scene tagger, and Qwen3D's chat template.
Please refer to the original papers for more details.

\subsection{Qwen 3.8-27B}
\label{sec:supp_qwen_prompts}
For Qwen 3.8-27B, we first provide the model with a system prompt that describes the task and the expected output format.
The query is then attached as a user message, with up to 64 image frames, each labeled with its index and capture time.
The model is instructed to respond with a JSON object containing the frame number and normalized coordinates of the target object(s).

\begin{minted}[breaklines, breakafter=d, fontsize=\scriptsize]{text}
You are shown a sequence of egocentric photos taken while someone walked through an indoor space, in chronological order (Frame 1 is earliest; the last frame is the current view). A question refers to one or more objects seen during the walk. Point at EACH object the question refers to --- one point per object --- giving the frame number it appears in and its location. An object may be seen most clearly in an earlier frame, not the last one; point wherever you see it best (an object the walker has moved past can still be pointed to in an earlier frame). Coordinates: x and y normalized to 0-1 with the origin at the top-left. Return no points if nothing matches.

Each image is labeled with its index and the time it was captured, in seconds since the walk began, like [image 7 | t=34.5s]. The images are a uniform sample of the walk, so consecutive images may be seconds apart.

Respond with ONLY a JSON object of this exact form and nothing else:
{"points": [{"frame": <int, the image index k from its label>, "x": <number>, "y": <number>}]}
One entry per object the question refers to, most likely first; empty list if none match.
\end{minted}

\noindent Query user message, for $k = 1, \ldots, K$ with $K \leq 64$:

\begin{minted}[breaklines, breakafter=d, fontsize=\scriptsize]{text}
[image 1 | t={time}s] <image 1>
[image 2 | t={time}s] <image 2>
...
[image K | t={time}s] <image K>
Question: "{referring expression}"
\end{minted}

\subsection{DAAAM}
\label{sec:supp_daaam_prompts}

The tool-using agent is first given a system prompt, tool descriptions, and answer format instructions as in the original implementation.
We then add a query message, a status message reporting the remaining tool and reasoning rounds, and a reasoning prompt that alternates with tool rounds.

\noindent
The query message attaches the referring expression and query time, and instructs the model to return the IDs of matching objects in order of confidence.
\begin{minted}[breaklines, breakafter=d, fontsize=\scriptsize]{text}
Find the object(s): "{referring expression}".
The current time is {query time} seconds.
Return the ids of the matching objects, most confident first.
\end{minted}

\noindent
Each tool round is preceded by a budget line, and each reasoning round by the reasoning prompt with its own budget line, which specifies the remaining number of tool and reasoning rounds.
A tool round without a tool call, or a reasoning round ending in an \texttt{ANSWER:} line, ends the episode early.

\begin{minted}[breaklines, breakafter=d, fontsize=\scriptsize]{text}
[budget] Tool rounds left including this one: {T}. Reasoning rounds left: {R}. You must commit to a final answer before the budget runs out.
\end{minted}

\begin{minted}[breaklines, breakafter=d, fontsize=\scriptsize]{text}
Stop and think before any more tool calls. In plain text: (1) summarize the evidence you have gathered that bears on the query --- object ids, their descriptions, positions, and first/last observed times; (2) reason step by step about what the query asks; (3) conclude. If you can answer now, end with a line 'ANSWER: <object ids, most confident first>'. If you genuinely need one more specific lookup, end with 'NEED: <what and why>'. If no object matches the query directly, answer with the closest possible fit instead of giving no answer. [budget] Reasoning rounds left including this one: {R}. Tool rounds left: {T}. If the budget is nearly out, commit to your best answer NOW.
\end{minted}

\noindent
Once the tool and reasoning rounds are complete, the model is prompted to produce a structured final answer based on the entire conversation, with two fields, \texttt{reasoning} and \texttt{answer} (the IDs of the matching objects exactly as the tools report them, most confident first).
The system message for this call is ``Respond only in the given format.'' followed by the answer-format instruction as in the original implementation, with the following request message:

\begin{minted}[breaklines, breakafter=d, fontsize=\scriptsize]{text}
Give your final answer for the original query now, based on the reasoning above. Keep the 'reasoning' field to at most two short sentences.
\end{minted}

\noindent
A failed parse is retried once with the following message:
\begin{minted}[breaklines, breakafter=d, fontsize=\scriptsize]{text}
Final answer now, strictly in the given format. The 'reasoning' field must be ONE short sentence.
\end{minted}

\subsection{DirectMe}
\label{sec:supp_directme_prompts}

At query time, DirectMe retrieves the 32 most relevant nodes from its scene graph, which are then listed as context lines in the prompt. Each context line has the form:

\begin{minted}[breaklines, breakafter=d, fontsize=\scriptsize]{text}
id=entity_012 | object=chair | color=black | relation=left | distance=2.31m | reachable=True | where={natural-language egocentric description}
\end{minted}
\noindent
where the color field is omitted when unknown and the last field is the method's own egocentric phrase for the node.
The context lines are sent alongside up to 32 keyframe images chosen by the method, and the model is instructed to return the IDs of the matching objects in order of confidence.

\begin{minted}[breaklines, breakafter=d, fontsize=\scriptsize]{text}
[DirectMe Spatial Memory @ t={query time}s]
Retrieved objects, ranked by retrieval score (one per line):
{context lines}

You are an egocentric grounding assistant. Use ONLY the provided keyframe images and the memory summary above.
Question time: {query time}s
Find the object(s): "{referring expression}"
Return the id(s) of the matching object(s) from the summary, most confident first, comma-separated. If no listed object matches, return exactly: none
Output format: ids: entity_XXX, entity_YYY
Your entire reply must be that single ids line. No explanation.
\end{minted}